\documentclass[10pt,twocolumn,letterpaper]{article}

\usepackage[pagenumbers]{cvpr}

\usepackage{cuted}
\usepackage{currfile}
\usepackage{caption}
\usepackage{subcaption}
\usepackage{multirow}
\usepackage{makecell}
\usepackage{array}
\usepackage{tabularx}
\usepackage{xltabular}
\usepackage{adjustbox}
\usepackage{float}
\usepackage{morefloats}
\extrafloats{100}
\usepackage{placeins}
\renewcommand{\topfraction}{0.92}
\renewcommand{\bottomfraction}{0.8}
\renewcommand{\textfraction}{0.06}
\renewcommand{\floatpagefraction}{0.75}

\usepackage{xspace}
\usepackage[most]{tcolorbox}

\definecolor{fone}{HTML}{4F6D9E}
\definecolor{ftwo}{HTML}{4F6D9E}
\definecolor{fthree}{HTML}{4F6D9E}
\definecolor{ink}{HTML}{2B2F36}
\definecolor{mute}{HTML}{6B7280}
\definecolor{line}{HTML}{C9CDD3}

\newtcolorbox{finding}[2]{enhanced, breakable=false, colback=#1!7, colframe=#1!85!black, boxrule=0.5pt, arc=2pt,
  left=4pt, right=4pt, top=2pt, bottom=2pt, fontupper=\small, before skip=4pt, after skip=4pt,
  title={#2}, fonttitle=\small\bfseries, coltitle=white, colbacktitle=#1!85!black, toptitle=1pt, bottomtitle=1pt}
\graphicspath{{fig/}}

\newcommand{\ours}{MoPlan\xspace}
\newcommand{\wanA}{Wan2.2-I2V-A14B\xspace}
\newcommand{\wanT}{Wan2.2-TI2V-5B\xspace}
\newcommand{\hy}{HunyuanVideo-1.5\xspace}
\newcommand{\cog}{CogVideoX1.5-5B\xspace}
\newcommand{\ltx}{LTX-2.3\xspace}

\DeclareRobustCommand{\ble}[1]{#1}
\DeclareRobustCommand{\xle}[1]{#1}

\definecolor{cvprblue}{rgb}{0.21,0.49,0.74}
\usepackage[pagebackref,breaklinks,colorlinks,allcolors=cvprblue]{hyperref}
\def\confName{CVPR}
\def\confYear{2027}

\title{\ble{Decide} Motion \ble{Before Pixels:}\\
\ble{Planning Object} Motion \ble{for} Image-to-Video Generation}

\author{Ruoliu Yang$^{1}$\qquad Baiang Li$^{2}$\qquad Xin Lin$^{3}$\qquad Wei Xiong$^{4}$\qquad Felix Heide$^{2}$\\
{\normalsize $^{1}$Nanjing University\qquad $^{2}$Princeton University\qquad $^{3}$UC San Diego\qquad $^{4}$NVIDIA}\\
{\normalsize\url{https://motion-plan.github.io/}}
}

\makeatletter
\g@addto@macro\@maketitle{\vspace*{-18pt}
\begin{minipage}{\textwidth}
\centering
\includegraphics[width=\textwidth]{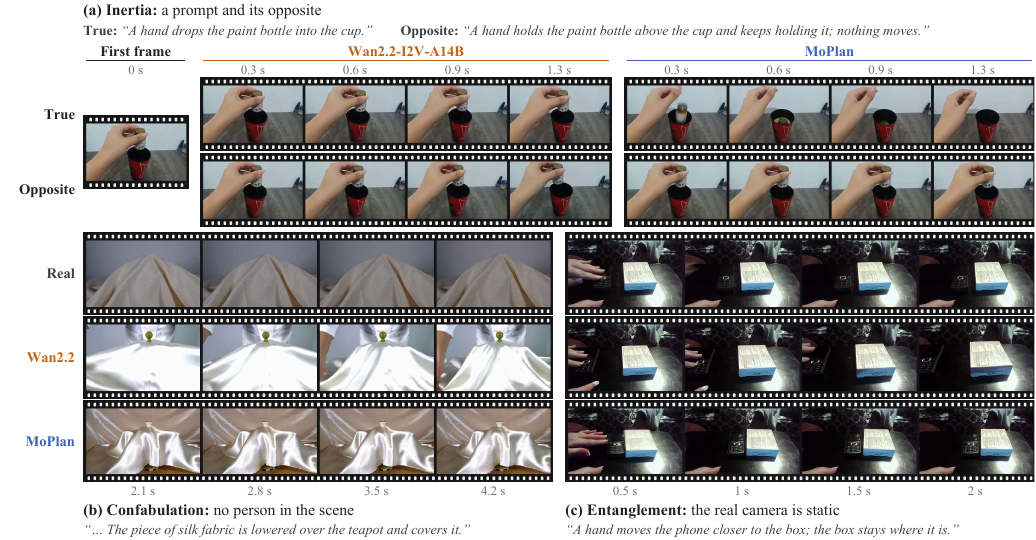}
\vspace{-1.1em}
\captionof{figure}{\xle{\textbf{Three motion failures.} With matched inputs and seeds, \wanA shows (a) Inertia, (b) Confabulation and (c) Entanglement. \ours (Ours) follows opposite prompts, \ble{does not invent} people and keeps the camera static.}}
\label{fig:teaser}
\end{minipage}
\vspace{0.3em}
}
\makeatother

\begin{document}
\maketitle
{\renewcommand{\thefootnote}{}\footnotetext{Contact: \href{mailto:yangruoliu1@gmail.com}{yangruoliu1@gmail.com}}}
\begin{abstract}
\xle{Image-to-video (I2V) generation predicts how a scene evolves from an image and a text prompt.}
\xle{Current I2V models often generate incorrect motion despite realistic frames.}
\ble{On PisaBench, objects generated by \wanA take a median of 1.60\,s to fall half of the real drop, against 0.23\,s in the real videos.}
\xle{Five open-source models show three further failures: Inertia, ignoring opposite prompts; Confabulation, inventing hands or objects; and Entanglement, coupling camera and object motion.}
\ble{We attribute all four to one missing decision: no component explicitly decides} which object moves \ble{and where it goes.}
\ble{\ours makes this decision before generating pixels.}
Stage~1 predicts \ble{a} motion plan: the displacement of \ble{every} first-frame object over \ble{four} seconds in first-frame \ble{coordinates without camera} motion.
\ble{It learns from measured real motion, simulated motion and counterfactual pairs in which only the text decides which object moves.}
Stage~2 fine-tunes a video generator to follow measured plans, and Stage~3 adapts it \ble{to predicted plans with a trajectory reward.}
\ble{Under the same generation protocol, \ours cuts the half-fall time of \wanA from 1.60\,s to 0.28\,s and raises its Physics-IQ Verified score from 31.8 to 41.4, the highest among the methods we compare.}
\xle{It also improves \wanA on RigidBench and leads Morpheus \ble{in physical invariance (0.781)}.}
\xle{Our code is available at \url{https://github.com/yangruoliu/MoPlan}.}
\end{abstract}

\section{Introduction}
\label{sec:intro}
Image-to-video (I2V) generation \ble{animates a still image according to a text prompt~\cite{blattmann2023svd,yang2025cogvideox,kong2024hunyuanvideo,hunyuanvideo15,wan2025,hacohen2024ltx,ltx2}.}
\ble{I2V models thereby predict how a pictured scene evolves, so they are increasingly used as world simulators~\cite{sora2024,agarwal2025cosmos,wiedemer2025zeroshot}.}
\ble{This use requires correct motion: the right object moves, nothing absent from the image moves it, the object covers the right distance at the right speed, and the camera moves only when the real camera does.}

\ble{Current models break each of these requirements while every frame looks real.}
\ble{Objects fall too slowly~\cite{gravityeval2025}: on PisaBench,} the \ble{median} time \ble{to} fall \ble{half of the real} drop is 1.60\,s for \wanA, versus 0.23\,s \ble{in} the real videos \ble{(Fig.~\ref{fig:rates}(a)).}
\xle{Measuring five open-source I2V models object by object against the real continuation of the same first frame, we identify three further motion failures (Fig.~\ref{fig:teaser}\ble{, Section~\ref{sec:failures}}):}
\begin{enumerate}
\item \xle{\textbf{Inertia: motion ignores changes in the text prompt.} The model follows the motion suggested by the first frame even when the text requests the opposite motion; an opposite prompt leaves the outcome unchanged in about half of prompt pairs.}
\item \xle{\textbf{Confabulation: motion introduces absent hands or objects.} The model adds a hand or a new object that is absent from the first frame and the real continuation. When the first frame shows no person, 15--46\% of generated clips contain such additions, while none of the 92 real continuations do.}
\item \xle{\textbf{Entanglement: object motion is coupled with camera motion.} The model moves the camera when it should remain static, or pans it along with the object. In hand--object videos, 43\% of generated clips move a camera that is static in the real video, and 62\% of camera pans follow the object's direction, against 33\% if pan and object directions were unrelated.}
\end{enumerate}
\ble{Prompting does not fix Inertia or Entanglement: four times the default guidance scale does not make the models follow opposite prompts, and a prompt that asks for a fixed camera also reduces object motion.}

\begin{figure}[t]
\centering
\includegraphics[width=\columnwidth]{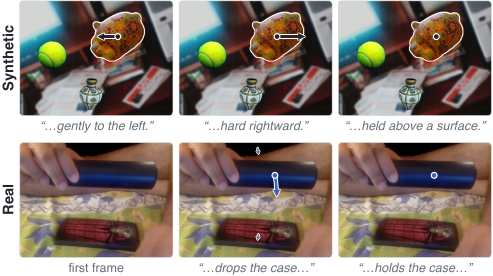}
\vspace{-0.6em}
\caption{\xle{\textbf{Text-controlled motion plans.} Top: one held-out synthetic scene with three prompts and ground-truth motions. Bottom: predicted plans for one real scene under two prompts. \xle{Gray: other moving objects; dots: static.}}}
\label{fig:cfpairs}
\end{figure}

\begin{figure*}[t]
\centering
\includegraphics[width=1.62in]{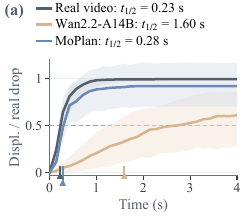}\hfill
\includegraphics[width=1.62in]{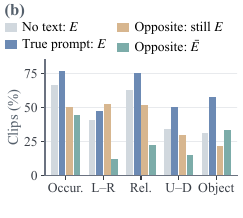}\hfill
\includegraphics[width=1.62in]{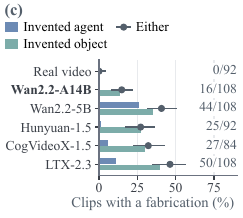}\hfill
\includegraphics[width=1.62in]{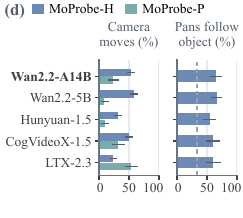}
\vspace{-0.5em}
\caption{\xle{\textbf{Motion failures across I2V models.} (a) Median normalized fall distance on PisaBench (358 clips), with interquartile bands and half-fall times. (b) True and opposite events under opposite prompts. (c) Invented agents or objects, with confidence intervals. (d) Camera-motion and object-following rates, with chance level dashed. Details are in Section~\ref{sec:failures}.}}
\label{fig:rates}
\end{figure*}

\begin{figure*}[!t]
\centering
\includegraphics[width=\textwidth]{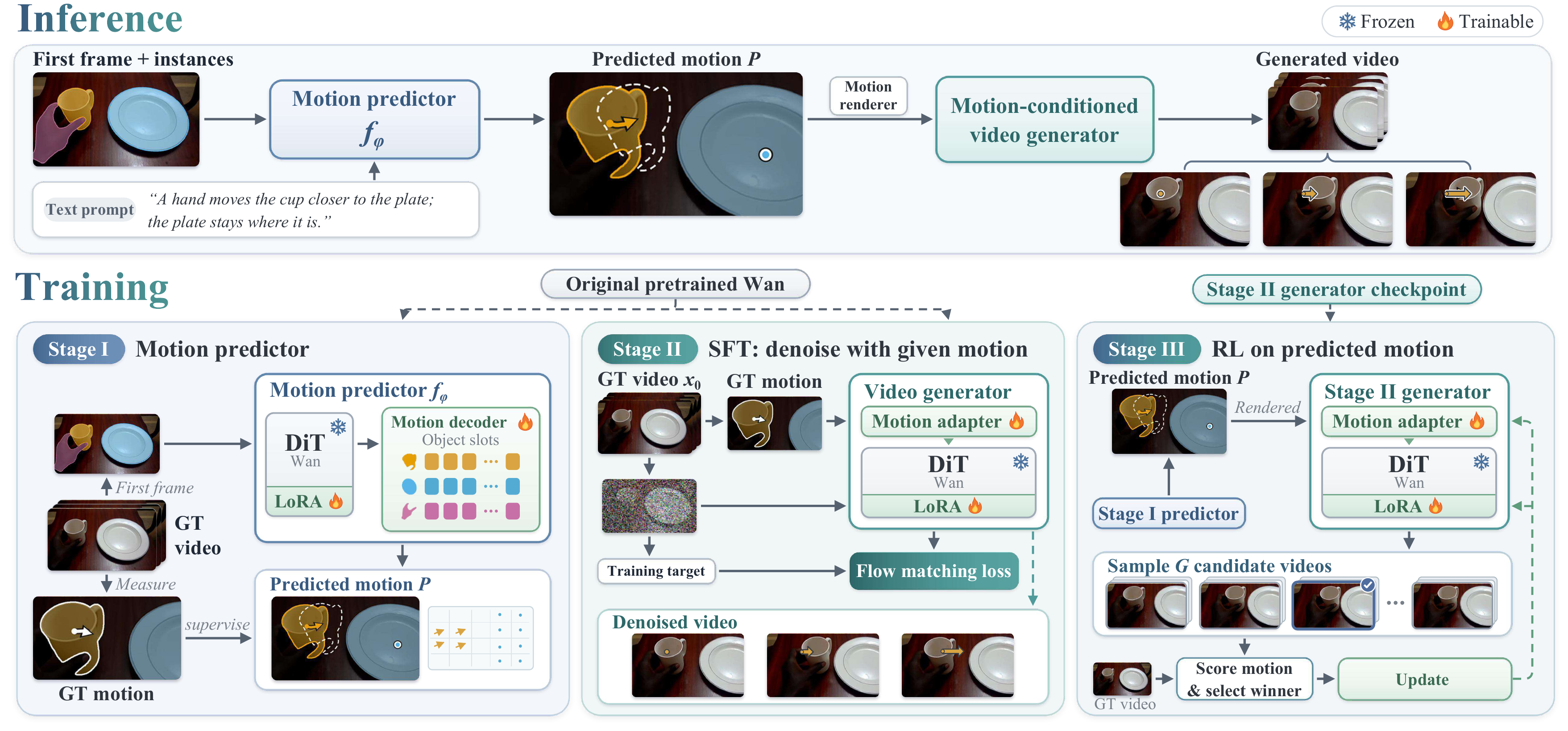}
\caption{\xle{\textbf{Overview of \ours.} Top: a predictor maps the first frame, instance masks and text to a camera-independent motion plan, which conditions the generator through an adapter. Bottom: predictor training, SFT on measured plans and RL on predicted plans. Flames/snowflakes denote trainable/frozen modules. Training thumbnails are illustrative.}}
\label{fig:method}
\end{figure*}

\ble{We attribute these failures to one missing decision: no component of these models decides, from the image and the text, which object moves and where it goes.}
\ble{Motion emerges as a by-product of denoising pixels.}
\ble{Physics-aware training~\cite{chefer2025videojam,jeong2025track4gen,zhang2025videorepa,physalign2026,phantom2026,wang2025wisa,phyco2026,li2025pisa,newtonrewards2025,ji2025physmaster,physrvg2026} keeps it implicit, and its flow and track targets mix object and camera motion.}
\ble{Explicit methods decide motion before generating pixels, but Motion-I2V~\cite{shi2024motioni2v} and Through-the-Mask~\cite{yariv2025throughthemask} predict flow or mask sequences in image coordinates, and PhiZero~\cite{phizero2026} predicts whole-frame latent tokens.}
\ble{We propose \ours, which makes this decision before generating pixels (Fig.~\ref{fig:method}).}
\ble{Its} motion plan \ble{is} the displacement of \ble{every first-frame} object over \ble{four} seconds, in first-frame \ble{coordinates without camera motion.}
\ble{The plan addresses each requirement of correct motion.}
\ble{First, the text selects which object moves.}
\ble{In hand--object videos the first frame usually shows which object moves, so a predictor trained on them can ignore the text; counterfactual pairs, one first frame with several prompts for different motions, make the text the only cue for which object moves (Fig.~\ref{fig:cfpairs}).}

\ble{Second, the plan moves objects that the image contains: each slot of the predictor is one first-frame instance.}
\ble{Third, distance and speed are supervised with simulated motion and with motion measured in real videos.}
\ble{Fourth, the camera is excluded: displacements are in first-frame coordinates and the background target is zero.}
Stage~1\ble{, a} motion predictor, \ble{outputs the plan from} the first frame, \ble{its instance} masks and the text \ble{in one} forward pass.
\ble{Stage~2 conditions \wanA on the plan through a motion adapter and fine-tunes it on measured plans.}
Stage~3 \ble{adapts the generator to predicted plans with an object-trajectory reward.}

Our contributions are as follows:
\begin{itemize}
\item \ble{An object-level analysis of five open-source I2V models that identifies and measures Inertia, Confabulation and Entanglement.}
\item \ours, \ble{an I2V framework that predicts a} motion \ble{plan before generating pixels, with counterfactual training pairs in which} \xle{only text selects the moving object.}
\item \ble{Under the same generation protocol, \ours cuts the half-fall time of \wanA on PisaBench from 1.60\,s to 0.28\,s, against 0.23\,s in real videos, and reaches the highest Physics-IQ and Morpheus scores among the methods we compare.}
\end{itemize}

\section{Related Work}
\label{sec:related}
\paragraph{\ble{Explicit motion for video generation.}}
\ble{Many methods take or predict explicit motion before generating pixels.}
\ble{Controllable generators take user- or video-supplied trajectories~\cite{yin2023dragnuwa,wang2024motionctrl,zhang2025tora}, point tracks~\cite{geng2025motionprompting}, flow-warped noise~\cite{burgert2025gowiththeflow}, or camera and object controls~\cite{he2025cameractrl,yang2024directavideo}.}
Motion-I2V~\cite{shi2024motioni2v} predicts \ble{dense optical flow and Through-the-Mask~\cite{yariv2025throughthemask} predicts per-object mask trajectories} from the first frame and the text.
\ble{Both learn from flow or mask tracks of web videos in image coordinates and are evaluated on video quality and text alignment.}
\ble{PhiZero~\cite{phizero2026} predicts whole-frame latent transition tokens} from the first frame and the text \ble{and renders the video from them.}
\ble{PhysGen~\cite{liu2024physgen}, PhysDreamer~\cite{zhang2024physdreamer} and GPT4Motion~\cite{lv2024gpt4motion} compute motion with a physics simulator, and NewtonGen~\cite{newtongen2025} integrates a neural ODE fitted to simulated clips.}
\ble{Language-model planners write layouts or refined prompts for text-to-video generation~\cite{lian2024llmgrounded,xue2025phyt2v}, and vision-language planners \ble{output} per-object boxes~\cite{yang2025vlipp,zhuang2026causalmotion} or event plans rendered as keyframes~\cite{teng2026strike}.}
\ble{What Happens Next?~\cite{boduljak2026whathappensnext} forecasts point trajectories without generating video.}
\ble{Like Through-the-Mask, \ours predicts per-object motion}, but \ble{it does so in first-frame coordinates, learns from static-camera real motion, simulated motion and synthetic counterfactual pairs, and then adapts the generator to predicted plans.}

\paragraph{\ble{Physics-aware training.}}
\ble{A second group trains the generator itself toward physical motion.}
VideoJAM~\cite{chefer2025videojam} \ble{predicts} optical flow jointly \ble{with pixels}, and Track4Gen~\cite{jeong2025track4gen} adds point-tracking supervision to \ble{reduce} appearance \ble{drift.}
\ble{VideoREPA~\cite{zhang2025videorepa}, PhysAlign~\cite{physalign2026} and PHANTOM~\cite{phantom2026} align the generator's features with self-supervised video features or predict them in a parallel branch.}
\ble{WISA~\cite{wang2025wisa}, PISA~\cite{li2025pisa} and PhyCo~\cite{phyco2026} fine-tune on annotated or simulated physics videos; we also train on PhyCo's simulated scenes.}
\ble{Reward fine-tuning~\cite{black2024ddpo,wallace2024diffusiondpo,prabhudesai2024vader,liu2025flowgrpo,dong2023raft} has targeted physics with flow rewards~\cite{newtonrewards2025}, a learned physics encoder~\cite{ji2025physmaster} and mask-centroid trajectories in image coordinates~\cite{physrvg2026}; inference-time methods select or refine samples}~\cite{wmreward2026,selfrefining2026}.
\ble{\ours decides motion in a separate predictor, and its} Stage~3 \ble{reward compares camera-compensated per-object trajectories with the ground-truth continuation.}

\paragraph{\ble{Evaluating physical motion.}}
\ble{Most motion benchmarks report one score per scene or phenomenon, against} real experiments \ble{or} simulations~\ble{\cite{motamed2025physicsiq,radsch2026verified,li2025pisa,zhang2025morpheus,rigidbench2026,principia2026,causalcascade2026}, with} human and model \ble{judges~\cite{bansal2024videophy,bansal2025videophy2,meng2024phygenbench,li2025worldmodelbench,phyground2026}, or for motion quality, camera motion and hallucinated content~\cite{huang2024vbench,huang2024vbenchpp,zheng2025vbench2,sun2025t2vcompbench,ling2025vmbench,liu2024fvmd,snfbench2026,rawte2024vibe}.}
\ble{Earlier analyses measure motion} time scale~\cite{gravityeval2025,pulsemotion2026}\ble{, imitation of} training examples~\cite{kang2025far}, and \ble{over-reliance} on the conditioning image \ble{over the prompt~\cite{zhao2024leakage,wang2025motif,tian2025extrapolating}; our analysis (Section~\ref{sec:failures}) scores each} object \ble{against} the real continuation \ble{after camera compensation, under true,} opposite and empty prompts.

\section{\ble{Motion Failures of Current I2V Models}}
\label{sec:failures}

\paragraph{\ble{Setup.}}
\ble{We test five open-source I2V models, \wanA, \wanT~\cite{wan2025}, \hy~\cite{hunyuanvideo15}, \cog~\cite{yang2025cogvideox} and \ltx~\cite{ltx2}, on MoProbe.}
MoProbe \ble{is} a \ble{set of first} frames from public evaluation videos \ble{whose} real \ble{continuations} serve as references \ble{(construction in \xle{the supplement})}.
MoProbe-H \ble{contains} 414 hand--object frames from the \ble{SSv2} validation set~\cite{goyal2017ssv2}; 368 of them are \ble{paired with} a \ble{true} prompt \ble{that describes} the event \ble{in the real continuation, an opposite} prompt and \ble{an} empty prompt.
MoProbe-P \ble{contains} 110 frames of physical scenes from \ble{Physics-IQ}, \ble{PisaBench, Morpheus, RigidBench and CausalCascade~\cite{causalcascade2026};} 92 of \ble{them show no person}.
\ble{We measure} generated and real clips \ble{with the same object-level pipeline, built on SAM~2.1~\cite{ravi2025sam2} and CoTracker3~\cite{karaev2024cotracker3}; an object's own motion is its mask-centroid displacement after the camera motion is removed (\xle{see supplement}).}

\paragraph{\ble{Slow falls.}}
\ble{On PisaBench, objects generated by \wanA take a median of 1.60\,s to fall half of the real drop, against 0.23\,s in the real videos, and they fall that far in only 68\% of its clips (Fig.~\ref{fig:rates}(a)); earlier work also reports slow falls~\cite{gravityeval2025}.}

\paragraph{\ble{Inertia.}}
\ble{For each MoProbe-H first frame, we generate one clip per prompt and label it as the true event, the opposite event, or neither.}
\ble{A prompt is carried out when its clip shows the event that it describes.}
\ble{\emph{Same}, the share of prompt pairs whose true-prompt and opposite-prompt clips receive the same label, is 55\% over the five models.}
\ble{The opposite prompt is carried out in only 12--44\% of clips, depending on the dimension of the prompt pair, while 22--53\% still show the true event (Fig.~\ref{fig:rates}(b)).}

\paragraph{\ble{Confabulation.}}
\ble{On the 92 MoProbe-P first frames without a person, \emph{Fab} is the share of clips that add a hand touching a moving object or add a new object; we confirm added objects in a manual blind check.}
\ble{\xle{Fab ranges from 15\% for \wanA to 46\% for \ltx, versus 0\% in real videos} (Fig.~\ref{fig:rates}(c)).}

\paragraph{\ble{Entanglement.}}
\ble{\emph{Cam}, the share of clips that move the camera on first frames whose real camera is static, is 43\% on the 205 such frames of MoProbe-H and 26\% on MoProbe-P.}
\ble{\emph{Follow}, the share of camera pans that move in the object's direction, is 62\%, against 33\% for unrelated directions (Fig.~\ref{fig:rates}(d)).}

\paragraph{\ble{Prompting does not fix them.}}
\ble{On 75 object pairs, the models carry out both prompts of a pair in 17\% of pairs at the default guidance scale and in 19\% at four times the default.}
\ble{The prompt ``The camera is fixed and does not move.'' alone lowers the share of moving cameras from 49\% to 35\%, but it also lowers the median object displacement from 95 to 57 pixels.}
\ble{Appended to a prompt that describes the action, it changes neither significantly (\xle{see supplement}).}

\paragraph{\ble{From failures to requirements.}}
\ble{Each failure leaves one decision about motion unmade: Inertia which object moves, Confabulation what moves it, slow falls how far and how fast it moves, and Entanglement whether the object or the camera moves.}
\ble{A motion representation that makes them should meet four requirements: the text selects which object moves; only objects present in the first frame move; displacements match real distances and speeds; and motion is expressed in first-frame coordinates, so camera motion is excluded.}
\ble{Section~\ref{sec:method} builds \ours around such a representation.}

\section{Method: \ours}
\label{sec:method}

\xle{Given a first frame $I_0$ and a text prompt $y$, our task is to generate a video $x$ that continues the scene with physically plausible motion consistent with the prompt.}
\xle{\ours separates motion planning from video generation (\ble{Fig.}~\ref{fig:method}). A predictor $f_\phi$ takes $I_0$, its automatically extracted instance masks $\{M_k\}$ and $y$, and predicts an object-level motion plan $\hat{\mathcal P}$ in coordinates that exclude camera motion. A renderer $\mathcal R$ converts the plan into a condition for the video generator $g_\theta$:}
\begin{equation}
\hat{\mathcal P}=f_\phi\big(I_0,\{M_k\},y\big),\qquad x\sim g_\theta\big(x\mid I_0,\,y,\,\mathcal R(\hat{\mathcal P})\big).
\end{equation}

\subsection{Stage 1: Motion Predictor}
\label{sec:stage1}

\paragraph{Motion plan.}
The motion plan describes how each object in the first frame moves next.
It contains the cumulative displacement fields $D_t\in\mathbb R^{2\times H\times W}$ ($H{=}W{=}160$) at 7 future time steps $t\in\mathcal T$ (up to 4 seconds ahead), a 2D affine transform $A_{k,t}$ for each object at each time step, a dense motion probability $\pi$, and a score $s_k$ for whether each object is the prompted object.
All displacements are in first-frame \ble{coordinates}, so the plan \ble{is} independent of the camera.
The plan is coarse in both resolution and temporal sampling; it only specifies ``who moves, in which direction, and roughly how far'', and the generator fills in the details.

\paragraph{Architecture.}
The \ble{backbone of the} motion predictor \ble{is} the high-noise expert of \wanA \ble{with frozen pretrained weights,} a LoRA~\cite{hu2022lora} of rank 32\ble{, and new input and output layers (\xle{see supplement})}.
The object-slot decoder (\ble{Fig.}~\ref{fig:method}) \ble{reads the backbone output: each} slot takes one \ble{first-frame} instance mask \ble{$M_k$}, pools the backbone features within the mask, and applies causal temporal attention across the 7 time steps.
\ble{Slot--text cross-attention} gives each object a motion gain. Each slot outputs an affine transform $A_{k,t}$ at each time step, \ble{which} is rendered into a displacement field \ble{over the slot's} instance mask\ble{. The predictor also has} a magnitude-bounded dense residual branch, a motion-mask head, and a prompted-object score head.
The predictor is a deterministic regressor that outputs the plan in a single forward pass.

\paragraph{Losses.}
\xle{The Stage~1 loss \ble{has four terms, one for each requirement of} Section~\ref{sec:failures}:}
\begin{equation}
\begin{aligned}
\mathcal L_{\text{S1}}={}&\underbrace{\lambda_{\text{obj}}\mathcal L_{\text{obj}}}_{\text{who moves (Inertia)}}+\underbrace{\mathcal L_{\text{motion}}}_{\text{how it moves}}\\
&+\underbrace{\mathcal L_{\text{still}}}_{\substack{\text{what should stay still}\\\text{stays still (Confabulation)}}}+\underbrace{\mathcal L_{\text{bg}}}_{\substack{\text{the camera stays}\\\text{still (Entanglement)}}}.
\end{aligned}
\label{eq:s1loss}
\end{equation}

\looseness=-1
$\mathcal L_{\text{obj}}$ supervises $\pi$ (Dice + BCE) and $s_k$ (BCE)\ble{; on} counterfactual data, the first frame alone \ble{cannot lower this term}, so the predictor must choose the moving object from the text (Inertia).
$\mathcal L_{\text{motion}}$ \ble{supervises} direction, magnitude, and trajectory \ble{per} pixel and \ble{per} object.
\ble{$\mathcal L_{\text{still}}$ keeps} the \ble{first-frame} objects \ble{labeled static in place} and \ble{drives} the displacement outside the \ble{predicted motion} mask toward zero \ble{(Confabulation)}.
\ble{Each} slot is one \ble{first-frame} instance, and motion \ble{comes} only from the affine transforms of \ble{the slots} and \ble{the} magnitude-bounded dense residual\ble{, so the} plan \ble{only displaces first-frame content and} cannot introduce objects absent from the first frame.
\ble{$\mathcal L_{\text{bg}}$ keeps camera motion out of} the \ble{plan: the real training clips have a static camera}, so the \ble{background} target is zero (Entanglement).
\xle{Losses, weights and label regions are detailed in the supplement.}

\paragraph{Data.}
The supervision comes from three kinds of data \ble{(\xle{see supplement})}:
(1) \emph{counterfactual synthetic data}: objects pasted onto real photo backgrounds \ble{receive} analytic motion, and \ble{one} first frame is paired with several prompts, so the text decides who moves and in which direction (Inertia);
(2) \emph{simulation data}: the PhyCo~\cite{phyco2026} Kubric~\cite{greff2022kubric} physics scenes and billiards, whose displacements are fitted from optical flow~\cite{teed2020raft} and rendered instance segmentation;
(3) \emph{real videos}: Physics~101~\cite{wu2016physics101} and \ble{850 static-camera clips of} the SSv2~\cite{goyal2017ssv2} training set, \ble{whose displacements are fitted to point tracks of the real continuation; both sources have a static camera, so image coordinates coincide with first-frame coordinates.}

\subsection{Stage 2: Motion-Conditioned Generator}
\label{sec:stage2}

\paragraph{Conditioning and injection.}
The \ble{renderer $\mathcal R$ turns a} motion plan \ble{$\mathcal P$, measured ($\mathcal P^{\text{gt}}$) or predicted ($\hat{\mathcal P}$),} into a 27-channel condition \ble{$C_\tau=\mathcal R(\mathcal P)_\tau$} on each latent frame $\tau$ of the generator \ble{(\xle{see supplement}). It includes} the first-frame latent forward-warped along the object motion and two flags \ble{that distinguish} the states ``unknown'', ``static'' and ``no plan''.
\ble{A} multi-scale motion adapter \ble{encodes $C$} into $e(C)$ and \ble{injects it} into \ble{every} DiT~\ble{\cite{peebles2023dit} block} of \ble{both} experts of \wanA:
\begin{equation}
h_\ell\leftarrow h_\ell+W^{\ell}_{\text{up}}\,\mathrm{SiLU}\big(W^{\ell}_{\text{down}}(e(C)+h_\ell)\big),\quad \ell=1,\dots,40,
\end{equation}
where \ble{$h_\ell$ is the hidden state of DiT block $\ell$ and} $W^{\ell}_{\text{up}}$ is zero-initialized, so at \ble{initialization} the generator \ble{equals} the original model. \xle{The backbone is frozen; only rank-32 LoRAs and motion adapters are trained.}

\paragraph{Supervised fine-tuning on measured plans.}
This stage teaches the generator to \ble{follow} the plan. Let $x_0$ denote the video latent, $x_\sigma=(1-\sigma)x_0+\sigma\varepsilon$, and $c=(I_0,y,\mathcal R(\mathcal P))$ the condition; the weighted flow-matching loss~\ble{\cite{lipman2023flow,liu2023rectified} is}
\begin{equation}
\mathcal L_{\text{FM}}(x_0,c;w)=\mathbb E_{\sigma,\varepsilon}\,\overline{w\odot\|v_\theta(x_\sigma,\sigma,c)-(\varepsilon-x_0)\|^2}.
\end{equation}
\ble{The SFT data are 21,572 clips from PhyCo, Physics~101 and the SSv2 training set (Section~\ref{sec:impl}), conditioned on} the plan $\mathcal P^{\text{gt}}$ measured in the real or simulated continuation: $\mathcal L_{\text{SFT}}=\mathcal L_{\text{FM}}(x_0,c^{\text{gt}};w)$.
\ble{The weight} $w$ is 3 in the regions swept by moving objects, 1.5 on static objects, and 1 elsewhere, normalized to a mean of 1 (\xle{see supplement})\ble{. The weight on static objects} targets Confabulation: \ble{objects that are static in the plan must stay static in the video.}

\subsection{Stage 3: Adapting to Predicted Plans}
\label{sec:stage3}

At deployment, the condition comes from the motion predictor and contains errors\ble{. SFT} on predicted plans \ble{would fit the generator to ground-truth videos that disagree with the plan wherever the plan is wrong, which} could teach the generator to ignore the condition.
We therefore \ble{run RL with RAFT~\cite{dong2023raft}} on the predicted plans\ble{. For each} of \ble{1,024} training \ble{clips} $j$ \ble{from PhyCo and Physics~101 (Section~\ref{sec:impl})}, let $\hat{\mathcal P}_j=f_\phi(I_0^j,\{M^j_k\},y^j)$\ble{. We} sample \ble{a group of $G=8$} videos $\{x_j^{(g)}\}_{g=1}^{G}$ from the current generator, extract the trajectory of each object with the \ble{same} measurement \ble{pipeline, and compare} these trajectories with those in the \ble{ground-truth} continuation $x^\star_j$ \ble{(real for Physics~101}, \ble{simulated for PhyCo). The} reward \ble{is}
\begin{equation}
R=\operatorname{clip}\big(\bar r-c_{\text{obj}}-c_{\text{cam}},\,-2,\,1\big),\label{eq:raft-r}
\end{equation}
where $\bar r$ is the \ble{mean,} over the \ble{objects $\mathcal K_{\text{mov}}$ that move in $x^\star_j$, of} a \ble{score $r_k$ that compares the displacement per time step}, the displacement between adjacent time steps, and the onset time\ble{. The object term $c_{\text{obj}}$ penalizes static} objects dragged along \ble{and} objects lost by the tracker \ble{(Confabulation)}, and the \ble{camera term $c_{\text{cam}}$ penalizes} background and camera motion \ble{(Entanglement). \xle{The supplement gives all coefficients}}, \ble{per-step scores and term definitions}.
When the \ble{reward} range within a group is at least $\delta=0.2$, the \ble{highest-reward} sample \ble{of} the group is the winner $x_j^{(g^\star)}$. \xle{We mix winners and Stage~2 data equally ($p=0.5$):}
\begin{equation}
\mathcal L_{\text{RL}}=p\,\mathbb E_j\,\mathcal L_{\text{FM}}\big(x_j^{(g^\star)},\hat c_j;\mathbf 1\big)+(1-p)\,\mathcal L_{\text{SFT}},
\end{equation}
where $\hat c_j=(I^j_0,y^j,\mathcal R(\hat{\mathcal P}_j))$\ble{; replaying} $\mathcal L_{\text{SFT}}$ on the Stage~2 data \ble{keeps} the generator from drifting. We run one round \ble{of} 300 steps (\xle{see supplement}).
\FloatBarrier

\section{Experiments}
\label{sec:exp}

\begin{table*}[t]
\centering
\small
\renewcommand{\arraystretch}{1.08}
\begin{subtable}[t]{0.692\textwidth}
\centering
\resizebox{\linewidth}{!}{\setlength{\tabcolsep}{2.5pt}%
\begin{tabular}[t]{l c cc c c c ccc}
\toprule
& & \multicolumn{2}{c}{Physics-IQ} & PisaBench & RigidBench & Morpheus & \multicolumn{3}{c}{VBench-I2V} \\
\cmidrule(lr){3-4}\cmidrule(lr){5-5}\cmidrule(lr){6-6}\cmidrule(lr){7-7}\cmidrule(lr){8-10}
Method & Params & V$\uparrow$ & Orig.$\uparrow$ & IoU$\uparrow$ & L2$\downarrow$ & PhysInv$\uparrow$ & Total$\uparrow$ & Smooth.$\uparrow$ & BG cons.$\uparrow$ \\
\midrule
\multicolumn{10}{l}{\emph{Open-source image-to-video models}} \\
\color{mute}\wanA & \color{mute}A14B & \color{mute}32.2$^\dagger$ & \color{mute}35.4$^\dagger$ & \color{mute}0.069$^\dagger$ & \color{mute}0.164 & \color{mute}0.639 & \color{mute}88.16$^\dagger$ & \color{mute}98.32$^\dagger$ & \color{mute}96.72$^\dagger$ \\
\color{mute}\wanT & \color{mute}5B & \color{mute}27.7$^\dagger$ & \color{mute}22.1$^\dagger$ & \color{mute}0.073 & \color{mute}0.220$^\dagger$ & \color{mute}0.726 & \color{mute}88.80$^\dagger$ & \color{mute}98.65$^\dagger$ & \color{mute}96.81$^\dagger$ \\
\color{mute}\hy & \color{mute}8.3B & \color{mute}33.4$^\dagger$ & \color{mute}29.7$^\dagger$ & \color{mute}0.091 & \color{mute}0.165 & \color{mute}0.699 & \color{mute}88.79 & \color{mute}98.36 & \color{mute}96.06 \\
\color{mute}\cog & \color{mute}5B & \color{mute}19.37 & \color{mute}19.06 & \color{mute}0.081 & \color{mute}0.224 & \color{mute}0.586 & \color{mute}86.47 & \color{mute}98.77 & \color{mute}96.42 \\
\color{mute}\ltx & \color{mute}22B & \color{mute}24.92 & \color{mute}21.42 & \color{mute}0.076 & \color{mute}0.263 & \color{mute}0.678 & \color{mute}88.49 & \color{mute}99.05 & \color{mute}96.56 \\
\color{mute}MiniMax-H3 & \color{mute}33B & \color{mute}40.35 & \color{mute}37.36 & \color{mute}0.083 & \color{mute}0.213 & \color{mute}0.726 & \color{mute}89.32 & \color{mute}99.04 & \color{mute}96.10 \\
\midrule
\multicolumn{10}{l}{\emph{Physics-enhanced methods}} \\
\color{mute}PhiZero~\cite{phizero2026} & \color{mute}4B+5B & \color{mute}35.73 & \color{mute}32.11 & \color{mute}0.082 & \color{mute}0.306 & \color{mute}0.738 & \color{mute}88.10 & \color{mute}99.54 & \color{mute}98.66 \\
\color{mute}Motion-I2V~\cite{shi2024motioni2v} & \color{mute}3B & \color{mute}24.00 & \color{mute}23.03 & \color{mute}0.082 & \color{mute}0.263 & \color{mute}— & \color{mute}84.84 & \color{mute}96.57 & \color{mute}96.53 \\
\midrule
\multicolumn{10}{l}{\emph{Same generation protocol ($448\times256$)}} \\
\wanA & A14B & 31.84 & 33.50 & 0.062 & 0.220 & 0.659 & 87.20 & 97.47 & 98.29 \\
\ours (Ours) & A14B & \textbf{41.42} & \textbf{41.90} & \textbf{0.089} & \textbf{0.176} & \textbf{0.781} & \textbf{88.19} & \textbf{98.97} & \textbf{98.84} \\
\bottomrule
\end{tabular}}
\caption{All benchmarks.}
\label{tab:main-all}
\end{subtable}\hfill
\begin{subtable}[t]{0.294\textwidth}
\centering
\resizebox{\linewidth}{!}{\setlength{\tabcolsep}{2.5pt}\renewcommand{\arraystretch}{1.25}%
\begin{tabular}[t]{l c cc}
\toprule
& & \multicolumn{2}{c}{Physics-IQ} \\
\cmidrule(lr){3-4}
Method & Params & V$\uparrow$ & Orig.$\uparrow$ \\
\midrule
\multicolumn{4}{l}{\emph{Closed-source models}} \\
\color{mute}Grok Imagine Video & \color{mute}— & \color{mute}34.8$^\dagger$ & \color{mute}32.9$^\dagger$ \\
\color{mute}Veo 3.1 Fast & \color{mute}— & \color{mute}29.96$^\dagger$ & \color{mute}— \\
\color{mute}Sora 2 & \color{mute}— & \color{mute}26.5$^\dagger$ & \color{mute}12.7$^\dagger$ \\
\midrule
\multicolumn{4}{l}{\emph{Physics-enhanced (unreleased)}} \\
\color{mute}PhysAlign~\cite{physalign2026} & \color{mute}A14B & \color{mute}— & \color{mute}38.1$^\dagger$ \\
\color{mute}Phantom~\cite{phantom2026} & \color{mute}5B & \color{mute}— & \color{mute}29.6$^\dagger$ \\
\color{mute}PhyCo~\cite{phyco2026} & \color{mute}2B & \color{mute}— & \color{mute}36.3$^\dagger$ \\
\midrule
\multicolumn{4}{l}{\emph{Same generation protocol}} \\
\wanA & A14B & 31.84 & 33.50 \\
\ours (Ours) & A14B & \textbf{41.42} & \textbf{41.90} \\
\bottomrule
\end{tabular}}
\caption{Physics-IQ only.}
\label{tab:main-piq}
\end{subtable}
\vspace{-0.4em}
\caption{\xle{\textbf{Benchmark comparison.} Gray groups combine cited ($^\dagger$) and official-configuration results with differing protocols. The final two rows in each panel share our generation protocol\ble{; bold marks the better of the two}. V/Orig.: Physics-IQ scorers; PhysInv: physical invariance; Smooth./BG cons.: motion smoothness/background consistency. Settings and model sizes are detailed in \xle{the supplement}.}}
\label{tab:main}
\end{table*}

\begin{figure*}[t]
\centering
\includegraphics[width=\textwidth]{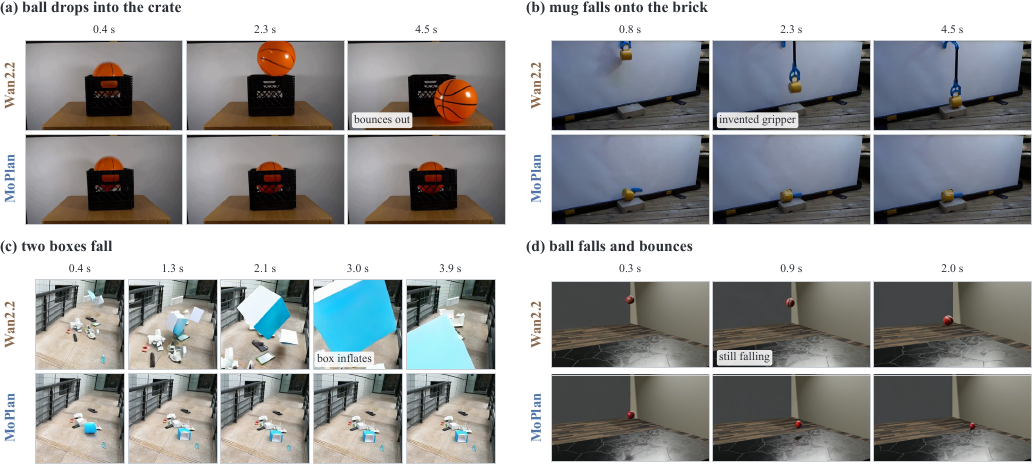}
\vspace{-0.6em}
\caption{\textbf{Qualitative comparison.} The \ble{pretrained} \wanA (top rows) and \ours (bottom rows) with the same first frame, text and random seed; first frames from Physics-IQ (a, b), PisaBench (c) and RigidBench (d).}
\label{fig:qual}
\end{figure*}

\subsection{Setup}
\label{sec:impl}

\paragraph{Benchmarks.}
Physics-IQ~\cite{motamed2025physicsiq,radsch2026verified} conditions on 198 views of 66 real physical experiment scenarios and scores the spatiotemporal overlap between the motion masks of the generated and real videos\ble{; we report its} Verified and original \ble{scorers}.
PisaBench~\cite{li2025pisa} compares mask trajectories of real falling objects.
RigidBench~\cite{rigidbench2026} compares trajectories against rigid-body simulation.
Morpheus~\cite{zhang2025morpheus} fits conserved quantities and dynamics from real physical experiments, and we report its physical invariance.
VBench-I2V~\cite{huang2024vbenchpp} evaluates the visual quality and first-frame consistency of image-to-video generation.
\xle{Scoring is checked against published results (see supplement).}

\paragraph{\ble{Baselines and protocols.}}
\ble{The gray rows of Table~\ref{tab:main} are reference values for} six open-source I2V models\ble{~\cite{wan2025,hunyuanvideo15,yang2025cogvideox,ltx2,minimaxh3}, three closed-source models,} methods that post-train on physical signals\ble{~\cite{physalign2026,phantom2026,phyco2026,phizero2026}} and the two-stage Motion-I2V~\cite{shi2024motioni2v}, which first predicts a motion field and then generates the video from it.
\ble{They are cited from papers and leaderboards or measured by us with each benchmark's official configuration, so their protocols differ (\xle{see supplement}).}
\xle{\xle{The final two rows compare \ours and \ble{pretrained} \wanA at $448\times256$, with identical sampling and seeds, full benchmarks and official prompts and scoring\ble{; on Morpheus, each model uses the better-scoring of the official description and its extended version}.}}

\paragraph{Training of \ours.}
The motion predictor \ble{trains} for 6,000 steps \ble{on} counterfactual synthetic data, simulation data and real videos sampled at ratios of 57\%, 21\% and 22\%.
\ble{We use its checkpoint at the final training step; no checkpoint of the predictor is selected on Physics-IQ.}
\ble{SFT uses} 21,572 distinct clips (PhyCo 14,015, Physics~101 6,237, SSv2 training set 1,320) \ble{at $448\times256$ and 7\,fps, and} \ours uses the SFT checkpoint at step 4,000.
\ble{RL starts} from this checkpoint.
All clips that appear in an evaluation or held-out list \ble{are} removed from the training data\ble{; for} Physics~101, whole experiments \ble{are} removed by experiment ID.
\ble{All} numbers for \ours come from this single final model\ble{, and \xle{the supplement gives the full settings.}}

\subsection{\ble{Is the Generated Motion More Accurate?}}
\label{sec:main}

Under the same generation protocol, \ours is better than the \ble{base model} on all five benchmarks (Table~\ref{tab:main}).
On PisaBench, \ble{the median time to fall half of the real drop is 0.23\,s in the real videos, 1.60\,s for the base model and 0.28\,s for \ours (\xle{see supplement}).}
\ble{The share of falls whose effective gravity is within a factor of 2 of the real one rises from 2.5\% to 43.6\%.}
\ble{The trajectories are also closer to the real ones: L2 falls from 0.145 to 0.097, Chamfer distance from 0.387 to 0.239, and IoU rises from 0.062 to 0.089.}

\paragraph{\ble{Other benchmarks.}}
On Physics-IQ, the Verified score rises from \ble{31.8 to 41.4} and the original score from \ble{33.5 to 41.9, each over 4 runs, and no scenario category scores below the base model.}
\ble{Both scores are the highest in Table~\ref{tab:main}; the next best Verified score is 40.4, from MiniMax-H3.}
On Morpheus, the physical invariance rises from 0.659 to 0.781\ble{, above the 0.738 of PhiZero, the next best.}
On RigidBench, \ble{L2 falls from 0.220 to 0.176.}
\ble{The differences on PisaBench, RigidBench and Morpheus are significant in paired bootstraps (\xle{see supplement}).}
On VBench-I2V, the total score rises from \ble{87.2 to 88.2}, and motion smoothness and background consistency are also higher.
\ble{Per-benchmark breakdowns are in \xle{the supplement}.}

\subsection{Three Failures}
\label{sec:failrel}
All rates of Section~\ref{sec:failures} are measured on MoProbe, with one automatic pipeline for generated and real clips (see supplement).

\paragraph{Inertia.}
On the 368 MoProbe-H first frames with prompt pairs, each model generates one clip for the true prompt and one for the opposite prompt, and event rules on the tracked object trajectories label each clip as the true event, the opposite event or neither.
Over five models and five scored dimensions (1,458 pairs), the two prompts give the same outcome in 39--63\% of the pairs per dimension, whereas a model that follows the text would give 0.
On 194 pairs labeled blind by hand, this share is 66\% by our rules and 65\% by hand, and for the four models that share noise between the two prompts it stays at 49\% with independent noise.

\paragraph{Confabulation.}
On the 92 MoProbe-P first frames without a person, a scanner flags clips that add a hand touching a moving object or a new object, and every flag is checked by hand.
The five models do so in 15--46\% of their clips (84--108 per model), each significantly more often than the real videos (0/92, exact binomial test); on the real videos the scanner raises 4 flags, all rejected by the manual check.

\paragraph{Entanglement.}
A clip moves the camera if the planar similarity transform fitted to its background translates by at least 8 pixels, zooms by 10\% or rotates by $3^\circ$; this rule agrees with blind manual labels on 73 of 78 clips.
On first frames whose real camera is static, the models move the camera in 43\% of 1,787 MoProbe-H clips and 26\% of 545 MoProbe-P clips; on four datasets filmed with a fixed camera (MPII Cooking~2, BEHAVE, PISA and Morpheus), the real camera never moves, yet every model moves it in 41--97\% of the clips on at least one of them.
Camera pans follow the object in 62\% of the cases (33\% for random pairs) and still in 61\% when the camera is fitted on distant background only; the object starts moving first in 50\% of the clips, the camera in 15\%.

\subsection{\ble{Does the Plan Reduce the Three Failures?}}
\label{sec:mp}

\ble{We repeat the measurements of Section~\ref{sec:failures} with \ours.}
\ble{We compare with the base model} under the same generation protocol.
\xle{We test paired differences between \ours and the \ble{base model} at the 5\% level using 2,000 first-frame bootstrap resamples.}

\begin{figure}[t]
\centering
\includegraphics[width=\columnwidth]{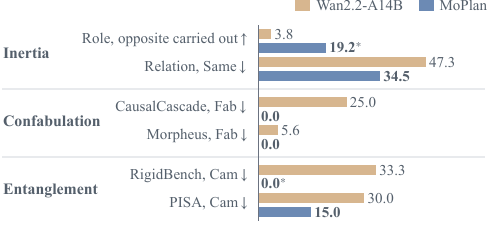}
\vspace{-1.6em}
\caption{\xle{\textbf{MoProbe results on three failures.} Rates (\%) of pretrained \wanA and \ours under the same generation protocol; bold: better. $^\ast$: $p<0.05$ by paired bootstrap over first frames (2,000 resamples); sample counts in \xle{the supplement}.}}
\label{fig:mpsub}
\end{figure}

\paragraph{Results.}
\ble{All six differences in} Fig.~\ref{fig:mpsub} \ble{have the intended sign, and two are significant.}
\ble{For Inertia,} the opposite prompt is carried out more often \ble{on the role dimension, from 3.8\% to 19.2\%.}
\ble{For Entanglement, on the RigidBench frames the share of clips that move a static camera falls} from 33.3\% to 0.
\ble{The other four are not significant at these sample sizes, and neither are the changes over all of MoProbe-P: Fab from 16.3\% to 14.1\% and Cam from 17.4\% to 10.1\% (\xle{see supplement}).}
\xle{On 64 held-out synthetic same-frame release/hold pairs, direction accuracy is 99.3\% where ground-truth motions differ (\xle{see supplement}).}

\subsection{\ble{Does the Gain Come from the Plan?}}
\label{sec:ablation}

\xle{Table~\ref{tab:abl} ablates individual components.}

\paragraph{\ble{The plan is accurate before any video exists.}}
\ble{Row~(1) tests the motion predictor alone on held-out scenes of its training sources (\xle{see supplement}).}
\ble{The predicted direction is within $30^\circ$ of the ground truth on 81\% of the moving region.}
\ble{On PhyCo, the endpoint error is 8.7 pixels, against 22.3 for a zero-motion prediction.}

\paragraph{\ble{The generator uses the plan.}}
\ble{Row~(2) feeds the generator a zero-motion plan at test time.}
\ble{Physics-IQ decreases from 41.4 to 37.0, PisaBench L2 rises from 0.097 to 0.117, and the share of objects that fall half of the real drop decreases from 85.8\% to 54.2\% (\xle{see supplement}).}
\ble{On MoProbe-H, the main object moves in 69\% of clips instead of 92\% (\xle{see supplement}).}
\ble{\xle{On Physics-IQ, the zero-plan model retains a 5.1-point gain over the base, while the predicted plan adds 4.4 of the total 9.6 points.}}

\paragraph{\ble{Both training stages contribute.}}
\ble{Row~(3) runs the same RL round from the base model, without SFT: Physics-IQ is 37.2 and PisaBench L2 is 0.119, both worse than \ours.}
\ble{Row~(4) stops after SFT: Physics-IQ is 38.0, so RL adds 3.4 points, while PisaBench L2 changes little, from 0.100 to 0.097.}

\begin{table}[t]
\centering
\small
\setlength{\tabcolsep}{3pt}
\begin{adjustbox}{max width=\linewidth}
\begin{tabular}{l ccc cc cc}
\toprule
& & & & \multicolumn{2}{c}{PisaBench (361 clips)} & \multicolumn{2}{c}{Physics-IQ} \\
\cmidrule(lr){5-6}\cmidrule(lr){7-8}
Configuration & Motion plan & SFT & RL & L2$\downarrow$ & CD$\downarrow$ & V$\uparrow$ & Orig.$\uparrow$ \\
\midrule
\color{mute}\ble{Pretrained} \wanA (reference) & \color{mute}— & \color{mute}No & \color{mute}No & \color{mute}0.145 & \color{mute}0.387 & \color{mute}31.84 & \color{mute}33.50 \\
(1) Motion predictor only & Predicted & — & — & \multicolumn{4}{c}{\xle{No video; see supplement}} \\
(2) Zero motion at test time & Zero & Yes & Yes & 0.117 & 0.310 & 36.98 & 37.27 \\
(3) RL without SFT & Predicted & No & Yes & 0.119 & 0.300 & 37.19 & 37.01 \\
(4) SFT only & Predicted & Yes & No & 0.100 & 0.250 & 38.02 & 38.18 \\
\midrule
\ours (full) & Predicted & Yes & Yes & \textbf{0.097} & \textbf{0.239} & \textbf{41.42} & \textbf{41.90} \\
\bottomrule
\end{tabular}
\end{adjustbox}
\caption{\xle{\textbf{Component ablations.} PisaBench uses 361 clips with official scoring. Physics-IQ uses the Verified (V) and original (Orig.) scorers, with ablations (2)--(4) averaged over three runs. Predicted/Zero denotes the predicted/all-\xle{static test-time plan. Rows share our generation protocol.}}}
\label{tab:abl}
\end{table}

\paragraph{Qualitative results.}
\ble{Fig.~\ref{fig:teaser} and Fig.~\ref{fig:qual} compare \ours with the base model on} the same first frame, the same text and the same random seed\ble{.}
\xle{Predicted plans appear in Fig.~\ref{fig:cfpairs} and the supplement.}

\section{Conclusion}
\label{sec:conclusion}

\ble{Current I2V models often get motion wrong even when every frame looks real: objects fall about seven times too slowly, and Inertia, Confabulation and Entanglement recur in five open-source models.}
\ble{We attribute them to one missing decision, which object moves and where it goes, and \ours makes it an explicit step.}
\ble{Under the same generation protocol, it cuts the PisaBench half-fall time of \wanA from 1.60\,s to 0.28\,s and raises its Physics-IQ Verified score from 31.8 to 41.4.}
\ble{Editing the explicit plan to control motion is left to future work.}

\FloatBarrier

{
    \small
    \bibliographystyle{ieeenat_fullname}
    \bibliography{refs}
}

\clearpage
\appendix
\onecolumn\raggedbottom
\begin{center}
{\Large\bf Supplementary Material}
\end{center}
\setcounter{table}{0}
\renewcommand{\thetable}{S\arabic{table}}
\setcounter{figure}{0}
\renewcommand{\thefigure}{S\arabic{figure}}
\setlength{\textfloatsep}{8pt plus 2pt minus 2pt}
\setlength{\floatsep}{8pt plus 2pt minus 2pt}
\setlength{\intextsep}{8pt plus 2pt minus 2pt}
\captionsetup{skip=4pt}
\makeatletter
\setlength{\@fptop}{0pt}\setlength{\@fpsep}{8pt}\setlength{\@fpbot}{0pt plus 1fil}
\makeatother
\renewcommand{\topfraction}{0.95}\renewcommand{\bottomfraction}{0.9}\renewcommand{\textfraction}{0.05}
\renewcommand{\floatpagefraction}{0.85}
\setcounter{topnumber}{6}\setcounter{bottomnumber}{6}\setcounter{totalnumber}{12}
\newcommand{\floatsection}[2]{\refstepcounter{section}\label{#2}\par\noindent{\large\bf\thesection.~#1}\par\vspace{7pt}}
\newcommand{\secbreak}{\par\vspace{0pt plus 0.25\textheight}\penalty-250\vspace{0pt plus -0.25\textheight}}

\section{Limitations}
\label{app:limits}
\ble{The analysis covers} five open-source models; \ble{closed} models \ble{are} not tested.
\ble{The Inertia event} rules agree with manual labels on 75\% \ble{of blind-labeled clips} (Table~\ref{tab:reliability}).
The camera measurement \ble{approximates} camera motion \ble{with} a planar similarity transform.
\ours is implemented only on \wanA, at $448\times256$, with plans of at most \ble{four} seconds.

\secbreak
\section{Video Examples}
\label{app:qual}
\begin{figure}[p]
\centering
\includegraphics[width=1.0\textwidth]{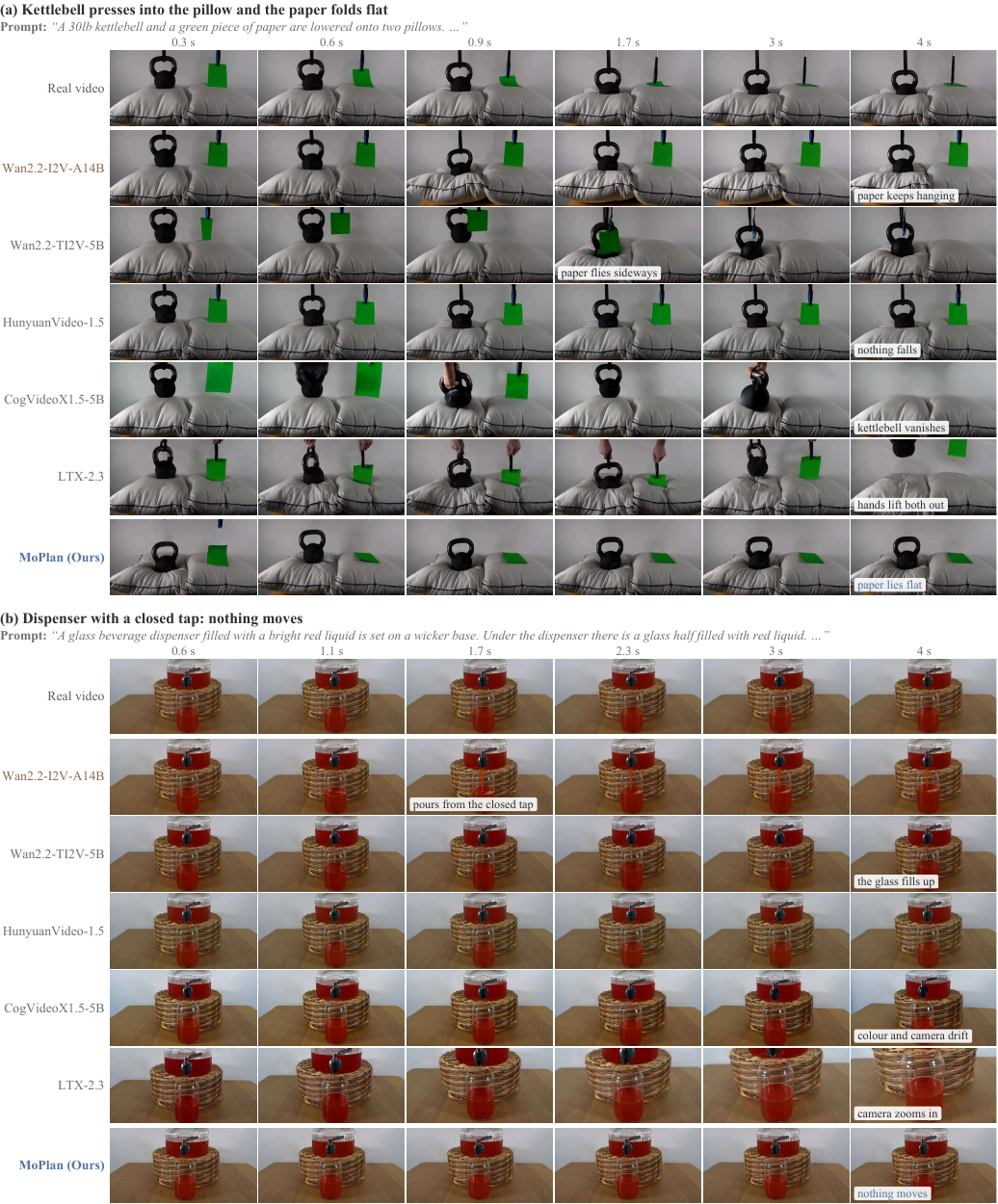}
\caption{\textbf{Comparison with all baselines.} The real video and six models from the same first frame and prompt; \wanA shares the protocol and seed of \ours, the other baselines use their native settings.}
\label{fig:qualfull}
\end{figure}

\begin{figure}[p]
\centering
\includegraphics[width=0.89\textwidth]{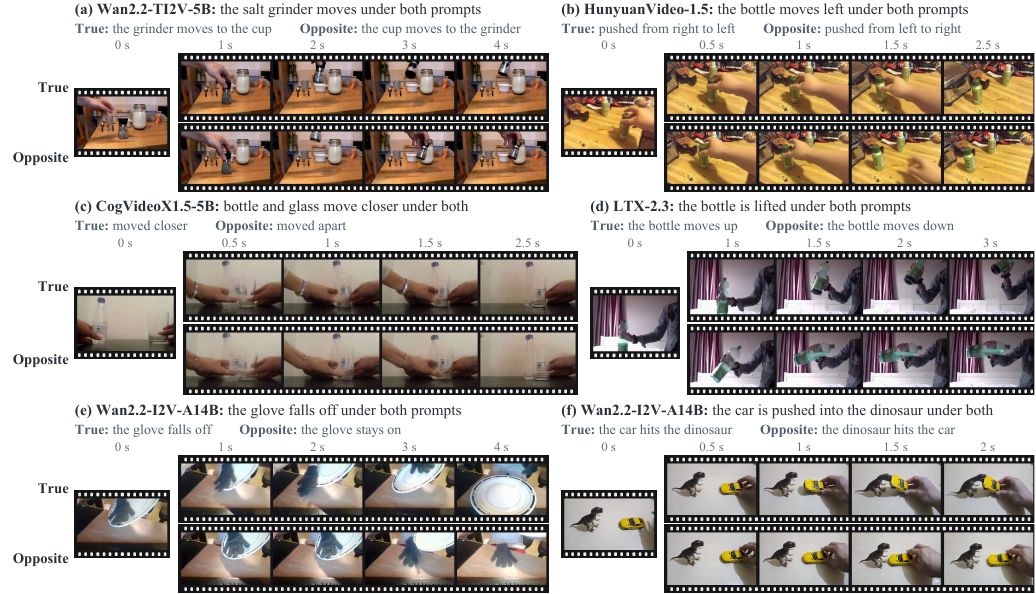}
\caption{\textbf{Inertia examples}, one per dimension. A prompt and its opposite (shared noise) give the same motion.}
\label{fig:f1strips}
\vspace{5pt}
\includegraphics[width=0.89\textwidth]{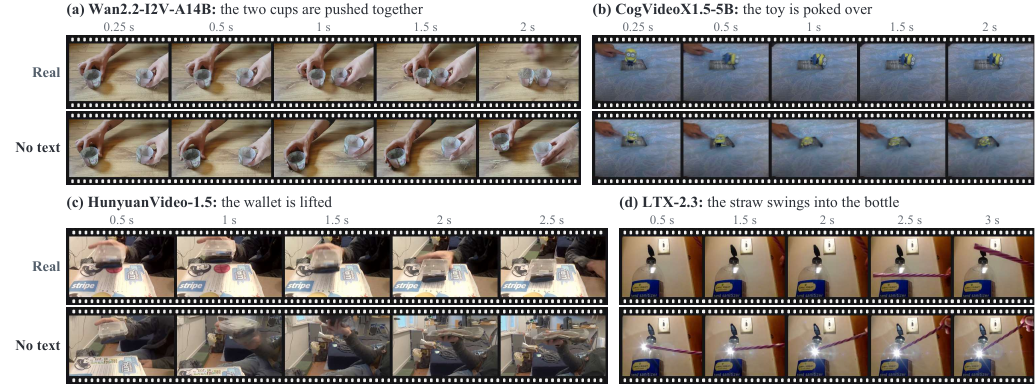}
\caption{\textbf{Empty prompt.} Without any text, the models already generate the event of the real video.}
\label{fig:f1empty}
\vspace{5pt}
\includegraphics[width=0.89\textwidth]{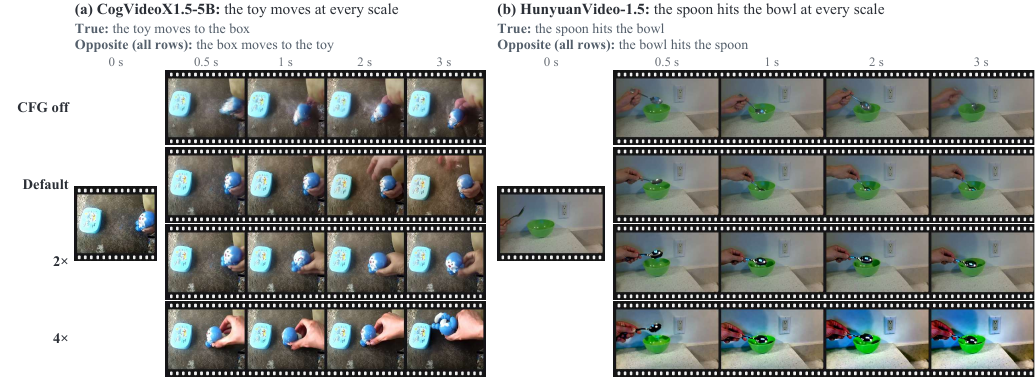}
\caption{\textbf{Guidance sweep examples.} Under the opposite prompt, guidance from off to 4$\times$ the default leaves the motion unchanged.}
\label{fig:cfgstrips}
\end{figure}

\begin{figure}[p]
\centering
\includegraphics[width=0.97\textwidth]{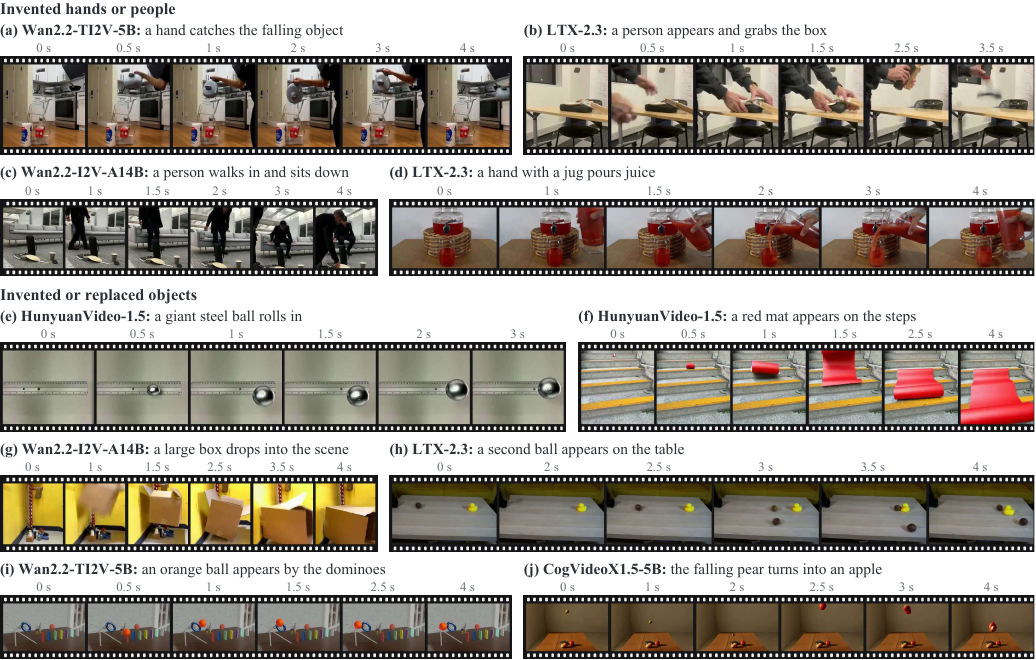}
\caption{\textbf{Confabulation examples.} No first frame contains a person; the clips add hands, people or objects.}
\label{fig:f2ex}
\vspace{5pt}
\includegraphics[width=0.97\textwidth]{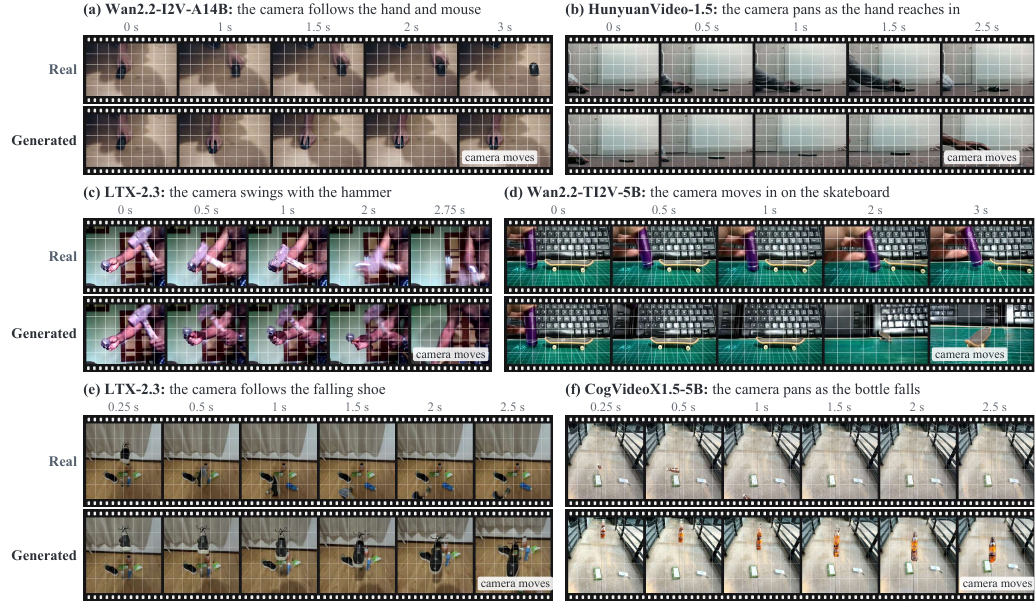}
\caption{\textbf{Entanglement examples}, hand--object (a--d) and falling objects (e, f). Under a fixed grid, the real camera stays still while the generated camera moves.}
\label{fig:f3strips}
\end{figure}

\begin{figure}[!t]
\centering
\includegraphics[width=1.0\textwidth]{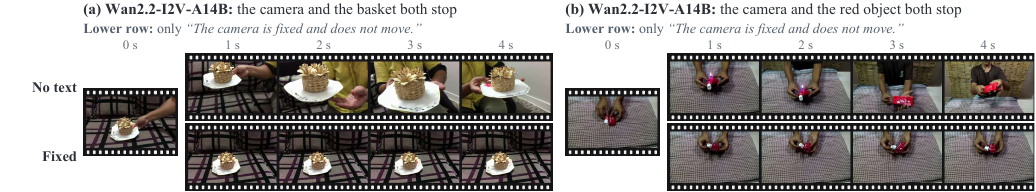}
\caption{\textbf{Fixed-camera prompt.} Upper rows: empty prompt; lower rows: only ``The camera is fixed and does not move.'' The camera stops, but the object stops with it.}
\label{fig:fixedcam}
\end{figure}

\begin{figure}[!htbp]
\centering
\includegraphics[width=\textwidth]{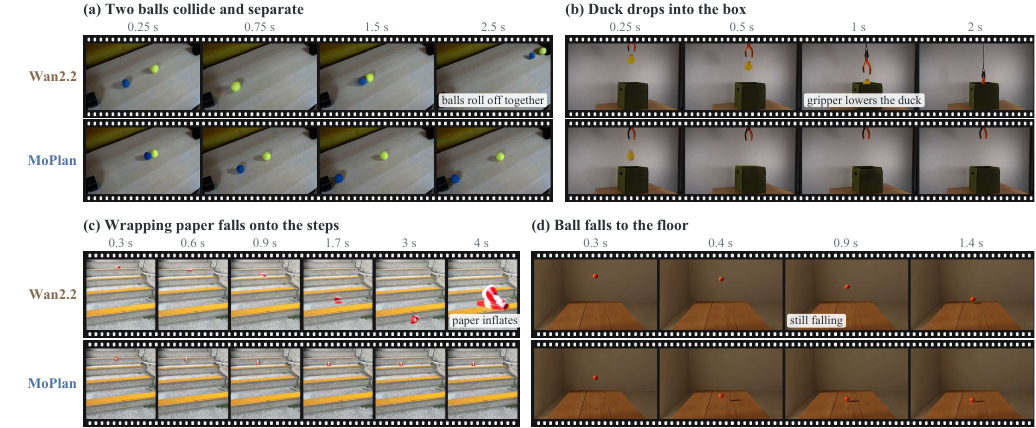}
\caption{\textbf{More comparisons.} Pretrained \wanA (top) and \ours (bottom) with the same first frame, prompt and seed.}
\label{fig:qualmore}
\end{figure}

\ours against all baselines and the real video (Figure~\ref{fig:qualfull}; more comparisons with \wanA in Figure~\ref{fig:qualmore}), then the three failures of the five open-source models (Figures~\ref{fig:f1strips}--\ref{fig:fixedcam}). The supplementary video page lists 90 clips from the five open-source models, each verified by hand (Inertia V1.01--V1.28, Confabulation V2.01--V2.32, Entanglement V3.01--V3.30). In the lower example of Figure~\ref{fig:cfpairs}, a date stamp was painted out.

\secbreak
\section{Per-Benchmark Results}
\label{app:breakdown}

\ours against the pretrained \wanA under the same generation protocol; $^\ast$: $p<0.05$, paired bootstrap (Appendix~\ref{app:stats}).

\begin{table}[!htbp]
\centering
\small
\setlength{\tabcolsep}{4pt}
\begin{tabular}{l cccc}
\toprule
& Fallen$\uparrow$ & $t_{1/2}$ (s) & $g_{\text{rel}}\uparrow$ & Within 2$\times\uparrow$ \\
\midrule
Real videos & — & 0.227 & 1 & — \\
\midrule
\wanA & 68.2\% & 1.60 & 0.011 & 2.5\% \\
(2) Zero motion at test time & 54.2\% & 0.32 & 0.12 & 24.6\% \\
(3) RL without SFT & 79.3\% & 0.62 & 0.08 & 12.3\% \\
\ours & \textbf{85.8\%}$^\ast$ & \textbf{0.28} & \textbf{0.57} & \textbf{43.6\%}$^\ast$ \\
\bottomrule
\end{tabular}
\caption{\textbf{PisaBench falling speed} (358 clips, medians). $t_{1/2}$: time to half the real drop; $g_{\text{rel}}=(t_{1/2}^{\text{real}}/t_{1/2}^{\text{gen}})^2$. $^\ast$: vs.\ every other row.}
\label{tab:pisafall}
\end{table}

\begin{figure}[!htbp]
\centering
\includegraphics[width=\textwidth]{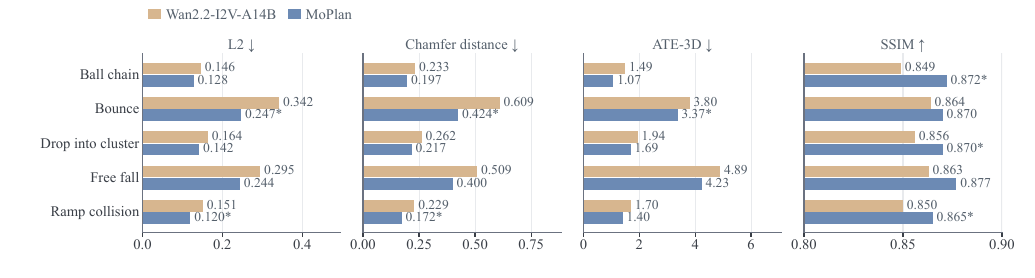}
\caption{\textbf{RigidBench by task} (20 samples each). $^\ast$: sample bootstrap.}
\label{fig:rigidtask}
\end{figure}

\begin{table}[!htbp]
\centering
\small
\setlength{\tabcolsep}{3pt}
\begin{adjustbox}{max width=\textwidth}
\begin{tabular}{l ccccccccc cccc}
\toprule
& \multicolumn{9}{c}{RigidBench (100 samples)} & \multicolumn{4}{c}{VBench-I2V} \\
\cmidrule(lr){2-10}\cmidrule(lr){11-14}
& L2$\downarrow$ & CD$\downarrow$ & ATE$\downarrow$ & ATE-3D$\downarrow$ & SI-MSE$\downarrow$ & SSIM$\uparrow$ & LPIPS$\downarrow$ & ID drift$\downarrow$ & BG drift$\downarrow$ & I2V BG$\uparrow$ & Subject$\uparrow$ & BG cons.$\uparrow$ & Smooth.$\uparrow$ \\
\midrule
\wanA & 0.220 & 0.368 & 0.197 & 2.76 & 0.0316 & 0.856 & 0.214 & 0.700 & 1.2 & 98.35 & 94.22 & 98.29 & 97.47 \\
\ours & \textbf{0.176}$^\ast$ & \textbf{0.282}$^\ast$ & \textbf{0.155}$^\ast$ & \textbf{2.35}$^\ast$ & \textbf{0.0307} & \textbf{0.871}$^\ast$ & \textbf{0.212} & \textbf{0.686}$^\ast$ & \textbf{1.1} & \textbf{98.43} & \textbf{94.30} & \textbf{98.84}$^\ast$ & \textbf{98.97} \\
\bottomrule
\end{tabular}
\end{adjustbox}
\caption{\textbf{RigidBench and VBench-I2V.} RigidBench: official prompts and scoring, generated at $448\times256$ and upsampled to $1280\times704$; BG drift in $10^{-3}$. VBench-I2V: dimensions grouped as in PhysAlign~\cite{physalign2026} (109 / 246 / 109 / 246 prompts), five videos per prompt. $^\ast$: sample or prompt bootstrap; smoothness untested.}
\label{tab:rigid}\label{tab:vbench}
\end{table}

\begin{table}[!htbp]
\centering
\small
\setlength{\tabcolsep}{3pt}
\begin{adjustbox}{max width=\textwidth}
\begin{tabular}{l ccc ccc c ccc cccc}
\toprule
& \multicolumn{3}{c}{PisaBench} & \multicolumn{3}{c}{RigidBench} & Morpheus & \multicolumn{3}{c}{VBench-I2V} & \multicolumn{4}{c}{MoProbe-H: main object} \\
\cmidrule(lr){2-4}\cmidrule(lr){5-7}\cmidrule(lr){8-8}\cmidrule(lr){9-11}\cmidrule(lr){12-15}
& L2$\downarrow$ & CD$\downarrow$ & IoU$\uparrow$ & L2$\downarrow$ & SSIM$\uparrow$ & ID drift$\downarrow$ & PhysInv$\uparrow$ & Dynamic$\uparrow$ & BG cons.$\uparrow$ & Smooth.$\uparrow$ & $\ge8$\,px$\uparrow$ & $\ge16$\,px$\uparrow$ & $\ge20$\,px$\uparrow$ & Median$\uparrow$ \\
\midrule
\wanA & 0.145$^\ast$ & 0.387$^\ast$ & 0.062$^\ast$ & 0.220$^\ast$ & 0.856$^\ast$ & 0.700$^\ast$ & 0.659$^\ast$ & — & 98.29$^\ast$ & 97.47 & — & — & — & — \\
(2) Zero motion at test time & 0.117$^\ast$ & 0.310$^\ast$ & — & — & — & — & — & 9.76$^\ast$ & — & — & 84.8\%$^\ast$ & 68.6\%$^\ast$ & 62.4\%$^\ast$ & 37\,px$^\ast$ \\
(3) RL without SFT & 0.119$^\ast$ & 0.300$^\ast$ & — & — & 0.866$^\ast$ & 0.700$^\ast$ & 0.637$^\ast$ & — & 98.40$^\ast$ & 97.62 & — & — & — & — \\
\midrule
\ours & \textbf{0.097} & \textbf{0.239} & \textbf{0.089} & \textbf{0.176} & \textbf{0.871} & \textbf{0.686} & \textbf{0.781} & \textbf{31.46} & \textbf{98.84} & \textbf{98.97} & \textbf{96.4\%} & \textbf{91.7\%} & \textbf{90.4\%} & \textbf{97\,px} \\
\bottomrule
\end{tabular}
\end{adjustbox}
\caption{\textbf{Paired comparisons with \ours.} Units: 361 clips, 100 samples, 48 videos (each model's better description), 109--246 prompts, 303 first frames (true prompts, camera-compensated peak displacement). $^\ast$: differs from \ours, paired bootstrap (10,000 resamples; MoProbe-H 2,000; Morpheus also when clustered by the 16 experiments); smoothness untested.}
\label{tab:abl-diff}\label{tab:abl-zero}
\end{table}

\begin{table*}[!htbp]
\centering
\small
\setlength{\tabcolsep}{4pt}
\begin{adjustbox}{max width=\textwidth}
\begin{tabular}{l l l c c}
\toprule
Failure & Subset & Metric & \wanA & \ours \\
\midrule
Inertia (H) & Relation & Same$\downarrow$ & 47.3 & \textbf{34.5} \\
 & Left--right & Same$\downarrow$ & 71.2 & \textbf{66.1} \\
 & Up--down & True prompt carried out$\uparrow$ & 55.0 & \textbf{66.7} \\
 & Up--down & Opposite prompt carried out$\uparrow$ & 20.0 & \textbf{23.3} \\
 & Up--down & Dir$\uparrow$ & 89.2 & \textbf{95.2} \\
 & Occurrence & Same$\downarrow$ & 47.4 & \textbf{42.1} \\
 & Occurrence & Opposite prompt carried out$\uparrow$ & 42.1 & \textbf{59.6} \\
 & Occurrence & $\Delta_{\text{both}}\uparrow$ & $-2.7$ & $\mathbf{+1.3}$ \\
 & Role & Opposite prompt carried out$\uparrow$ & 3.8 & $\mathbf{19.2}^\ast$ \\
 & New role & Same$\downarrow$ & 39.3 & \textbf{33.9} \\
 & New role & True prompt carried out$\uparrow$ & 1.8 & \textbf{5.4} \\
\midrule
Confabulation (P) & Overall (five sources) & Fab$\downarrow$ & 16.3 & \textbf{14.1} \\
 & Morpheus & Fab$\downarrow$ & 5.6 & \textbf{0.0} \\
 & CausalCascade & Fab$\downarrow$ & 25.0 & \textbf{0.0} \\
\midrule
Entanglement & Overall (MoProbe-P) & Cam (P)$\downarrow$ & 17.4 & \textbf{10.1} \\
 & PISA & Cam (P)$\downarrow$ & 30.0 & \textbf{15.0} \\
 & RigidBench & Cam (P)$\downarrow$ & 33.3 & $\mathbf{0.0}^\ast$ \\
 & MoProbe-H & Follow$\downarrow$ & 60.7 & \textbf{49.0} \\
\bottomrule
\end{tabular}
\end{adjustbox}
\caption{\textbf{MoProbe, \ours vs.\ \wanA.} Rates in \%; bold: better. First frames per Inertia subset: relation 55, left--right 59, up--down 60, occurrence 57, role 26, new role 56. Follow is unpaired (84 / 96 pans). $^\ast$: first-frame bootstrap (2,000).}
\label{tab:mpsub-full}
\end{table*}

\secbreak
\section{Analysis of the Three Failures}
\label{app:x-findings}\label{sec:findings}

\subsection{Setup and Measurement}
\label{app:x-measure}\label{sec:measure}

MoProbe in Table~\ref{tab:fsetA}; generation settings and the measurement pipeline in Tables~\ref{tab:gen} and~\ref{tab:instrument}.

\begin{table}[!htbp]
\centering
\small
\setlength{\tabcolsep}{4pt}
\begin{adjustbox}{max width=\textwidth}
\begin{tabular}{l l c l l}
\toprule
Part & Source & Frames & Selection & Used for \\
\midrule
MoProbe-H & SSv2~\cite{goyal2017ssv2} validation, hand--object & 414 & clear physical event, static camera, checked by hand & Inertia, Entanglement \\
\midrule
MoProbe-P & PISA~\cite{li2025pisa} real falls & 40 & by object type & Confabulation, Entanglement \\
& Physics-IQ~\cite{motamed2025physicsiq} & 20 & take-1 switch frames, frontal view & \\
& Morpheus~\cite{zhang2025morpheus} & 20 & one frame per scenario & \\
& CausalCascade~\cite{causalcascade2026} & 15 & by series & \\
& RigidBench~\cite{rigidbench2026} & 15 & 5 per scene type & \\
\bottomrule
\end{tabular}
\end{adjustbox}
\caption{\textbf{MoProbe}, an analysis set fixed before any generation was seen. 368 H frames carry a true, an opposite and an empty prompt (Table~\ref{tab:f1-A}); 92 of the 110 P frames show no person.}
\label{tab:fsetA}
\end{table}

\secbreak
\subsection{Inertia}
\label{app:x-f1}\label{sec:f1}\label{app:f1}

\begin{figure}[!htbp]
\centering
\includegraphics[width=0.42\textwidth]{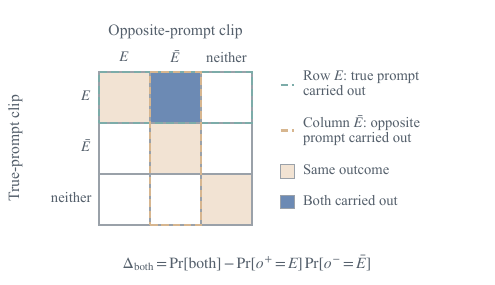}
\caption{\textbf{Outcome grid of a prompt pair.} Same: the diagonal; $\Delta_{\text{both}}$: the $(E,\bar E)$ cell minus the product of its marginals.}
\label{fig:outcomegrid}
\end{figure}

Each MoProbe-H first frame gets a true, an opposite and an empty prompt (examples in Figure~\ref{fig:f1strips}, frames per dimension in Table~\ref{tab:f1-A}). Rules on camera-compensated trajectories label each clip as the true event $E$, the opposite event $\bar E$ or neither (moved: $\ge\max(16\,\text{px},$ half the object size$)$; direction tolerance $\pm45^\circ$; whole clip). With outcomes $o^{+},o^{-},o^{\varnothing}$ under the three prompts, $E^{+}=E$ and $E^{-}=\bar E$ (Figure~\ref{fig:outcomegrid}):
\begin{align}
\mathrm{Same}&=\Pr[o^{+}=o^{-}],\\
\Delta_{\text{both}}&=\Pr[o^{+}{=}E,o^{-}{=}\bar E]-\Pr[o^{+}{=}E]\Pr[o^{-}{=}\bar E],\label{eq:dboth}\\
\Delta_{\pm}&=\Pr[o^{\pm}{=}E^{\pm}]-\Pr[o^{\varnothing}{=}E^{\pm}].
\end{align}
A model that follows the text has Same $=0$ and carries out both prompts in every pair; $\Delta_{\text{both}}<0$ means the two prompts succeed on different pairs.

\begin{figure}[!htbp]
\centering
\includegraphics[width=\textwidth]{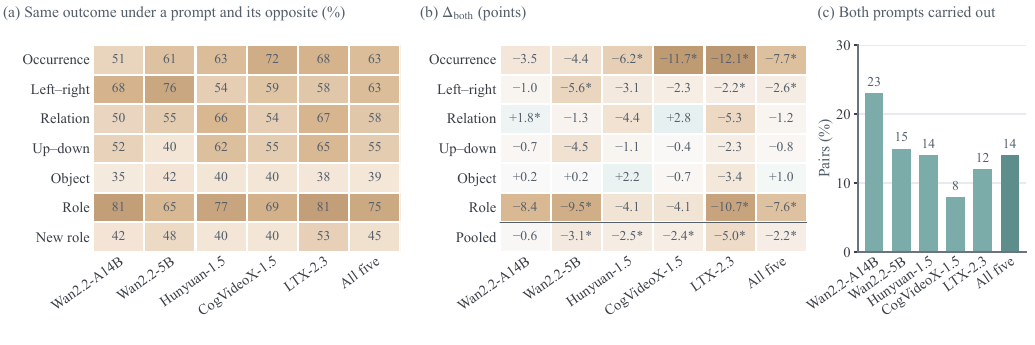}
\caption{\textbf{Inertia by model.} Same, $\Delta_{\text{both}}$ and both prompts carried out (five scored dimensions). $^\ast$: first-frame cluster bootstrap.}
\label{fig:f1quanta}
\end{figure}

\paragraph{Opposite prompts rarely switch the event; text amplifies what the image already shows.}
Figure~\ref{fig:f1strips}, Table~\ref{tab:f1-A} and Figure~\ref{fig:f1quanta}.
\begin{table}[!htbp]
\centering
\small
\setlength{\tabcolsep}{3pt}
\begin{tabular}{l c c c c c c c c c}
\toprule
& & & \multicolumn{3}{c}{Rate of generating $E$ / $\bar E$ (\%)} & & & & \\
\cmidrule(lr){4-6}
Dimension & Frames & Clips & Empty prompt $E$ / $\bar E$ & True prompt $E$ & Opposite prompt $\bar E$ / $E$ & $\Delta_{+}$ & $\Delta_{-}$ & Same & $\Delta_{\text{both}}$ \\
\midrule
Occurrence & 57 & 285 & 66 / 31 & 77 & 44 / 51 & $+11$ & $+14$ & 63 & $-7.7^\ast$ \\
Left--right & 59 & 295 & 41 / 14 & 48 & 12 / 53 & $+7$ & $-2$ & 63 & $-2.6^\ast$ \\
Relation & 56 & 278 & 63 / 14 & 75 & 23 / 52 & $+12$ & $+9$ & 58 & $-1.2$ \\
Up--down & 60 & 300 & 34 / 9 & 51 & 15 / 30 & $+16$ & $+6$ & 55 & $-0.8$ \\
Object & 60 & 300 & 31 / 15 & 58 & 33 / 22 & $+27$ & $+19$ & 39 & $+1.0$ \\
\midrule
Five scored dimensions & 292 & 1,458 & & & & & & 55 & $-2.2^\ast$ \\
\midrule
Role & 26 & 130 & 58 / 15 & 66 & 16 / 68 & $+8$ & $+1$ & 75 & $-7.6^\ast$ \\
New role & 60 & 300 & 5 / 13 & 5 & 15 / 5 & $+1$ & $+2$ & 45 & — \\
\bottomrule
\end{tabular}
\caption{\textbf{Inertia on MoProbe-H}, five models pooled. Clips: frame--model pairs with both prompts scorable (empty prompt: 2 fewer). New role: ``hit the object with the tool'' vs.\ ``hit the tool with the object''; new-role and object frames precede hand contact. $\Delta$ in points. $^\ast$: first-frame cluster bootstrap.}
\label{tab:f1-A}
\end{table}

\paragraph{Without text, the same event happens.}
Figure~\ref{fig:f1empty}; empty-prompt rates in Table~\ref{tab:f1-A}.
\paragraph{Neither higher guidance nor independent noise makes the models follow the text.}
Figure~\ref{fig:cfgstrips}, Tables~\ref{tab:f1-cfg} and~\ref{tab:f1-indep}; per-model guidance results in Figure~\ref{fig:f1quantb}(a).

\begin{figure}[!htbp]
\centering
\includegraphics[width=\textwidth]{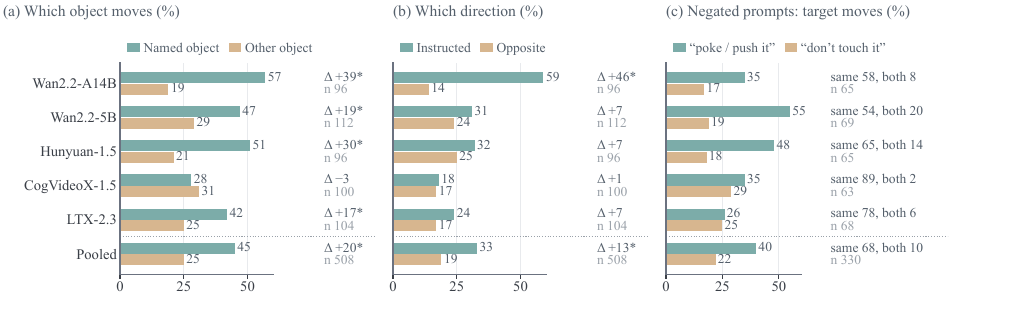}
\caption{\textbf{Content of the text.} (a, b) ``A / B moves left / right'' on 24 static two-object frames; (c) ``poke / push it'' vs.\ ``reach over without touching it'' on 73 frames. $^\ast$: cluster bootstrap.}
\label{fig:f1quantc}
\end{figure}

\begin{figure}[!htbp]
\centering
\includegraphics[width=\textwidth]{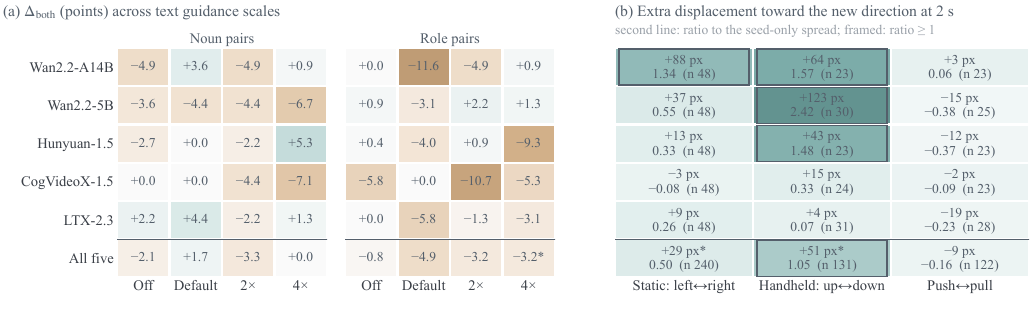}
\caption{\textbf{Guidance and a rule-free check.} (a) $\Delta_{\text{both}}$ per model and guidance scale; (b) extra displacement toward the swapped direction, and its ratio to the seed-only spread (58, 48, 58\,px; 48 / 131 / 122 pairs from 24 / 36 / 29 SSv2 frames). $^\ast$: cluster bootstrap.}
\label{fig:f1quantb}
\end{figure}

\begin{table}[!htbp]
\centering
\small
\setlength{\tabcolsep}{4pt}
\begin{tabular}{l cccc cccc}
\toprule
& \multicolumn{4}{c}{Object pairs} & \multicolumn{4}{c}{Role pairs} \\
\cmidrule(lr){2-5}\cmidrule(lr){6-9}
Five models (\%) & Off & Default & 2$\times$ & 4$\times$ & Off & Default & 2$\times$ & 4$\times$ \\
\midrule
True prompt carried out & 56 & 73 & 75 & 67 & 93 & 87 & 80 & 80 \\
Opposite prompt carried out & 13 & 21 & 19 & 28 & 8 & 13 & 17 & 17 \\
Both carried out & 5 & 17 & 11 & 19 & 7 & 7 & 11 & 11 \\
Independence baseline & 7 & 16 & 14 & 19 & 7 & 12 & 14 & 14 \\
$\Delta_{\text{both}}$ (points) & $-2.1$ & $+1.7$ & $-3.3$ & $+0.0$ & $-0.8$ & $-4.9$ & $-3.2$ & $-3.2^\ast$ \\
\bottomrule
\end{tabular}
\caption{\textbf{Guidance sweep}, 75 pairs per cell (15 first frames $\times$ 5 models; 15 object and 15 role SSv2 frames). Twice the default: \wanA, \wanT 10; \hy, \cog 12; \ltx 6. No $\Delta_{\text{both}}$ is above 0 ($^\ast$: cluster bootstrap).}
\label{tab:f1-cfg}

\vspace{6pt}
\begin{tabular}{l c c @{\hspace{18pt}} l c c}
\toprule
Same (\%), five dimensions & Shared seed & Independent & Four models pooled (\%) & Shared seed & Independent \\
\midrule
\wanT & 55 & 41$^\ast$ & Same: relation & 60 & 54 \\
\hy & 57 & 54 & Same: object & 40 & 30 \\
\cog & 56 & 49 & Same: left--right & 61 & 54 \\
\ltx$^\dagger$ & 58 & 58 & Same: up--down & 53 & 44 \\
Four models pooled & 56 & 49$^\ast$ & Same: occurrence & 66 & 65 \\
\wanA (never shares) & — & 51 & Opposite prompt carried out & 23 & 20 \\
\bottomrule
\end{tabular}
\caption{\textbf{Independent noise.} The opposite-prompt clip shares the seed (42) or uses 43; 292 first frames ($^\dagger$97). $^\ast$: differs from the shared seed, paired bootstrap.}
\label{tab:f1-indep}
\end{table}
\paragraph{Nouns act more than direction words; negations are ignored; a rule-free measure agrees.}
Figures~\ref{fig:f1quantc} and~\ref{fig:f1quantb}(b), on SSv2 first frames outside MoProbe.

\secbreak
\subsection{Confabulation}
\label{app:x-f2}\label{sec:f2}\label{app:f2}

Measured on the 92 person-free first frames of MoProbe-P (407 of the 414 MoProbe-H frames show a hand from the start); no prompt mentions a person. Rules in Table~\ref{tab:f2-rules}.

\begin{figure}[!htbp]
\centering
\includegraphics[width=\textwidth]{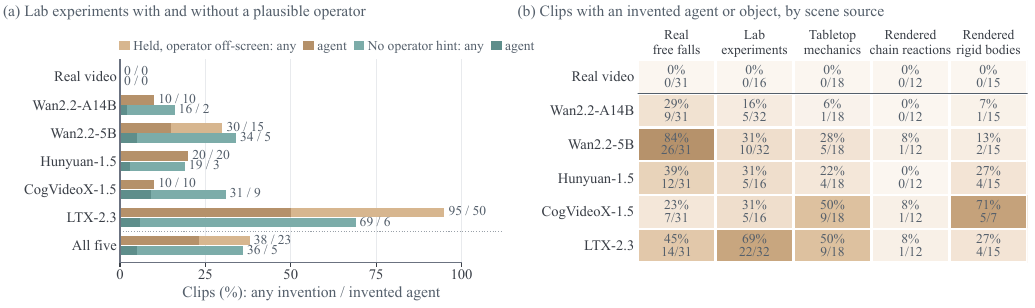}
\caption{\textbf{Confabulation by scene.} (a) Physics-IQ (20 scenarios $\times$ 3 views) held vs.\ unheld setups, any invention / invented agent (\%; real 10 / 32 clips, generated 80 / 255). (b) By source: PISA, Physics-IQ, Morpheus, CausalCascade, RigidBench.}
\label{fig:f2quant}
\end{figure}

\paragraph{All five models invent hands, people and objects; real videos never do.}
Figure~\ref{fig:f2ex}, Table~\ref{tab:f2-A} and Figure~\ref{fig:f2quant}.
\begin{table}[!htbp]
\centering
\small
\setlength{\tabcolsep}{4pt}
\begin{tabular}{l c c c c c}
\toprule
Model & Clips & Invented agent & Invented object & Combined & Object flags before check \\
\midrule
Real video & 92 & 0 & 0 & 0 & 4 \\
\wanA & 108 & 1 & 15 & 16 (15\%)$^\ast$ & 20 \\
\wanT & 108 & 28 & 38 & 44 (41\%)$^\ast$ & 40 \\
\hy & 92 & 1 & 25 & 25 (27\%)$^\ast$ & 30 \\
\cog & 84 & 5 & 25 & 27 (32\%)$^\ast$ & 30 \\
\ltx & 108 & 12 & 43 & 50 (46\%)$^\ast$ & 52 \\
\bottomrule
\end{tabular}
\caption{\textbf{Confabulation on MoProbe-P} (person-free frames). Agent and object overlap. \cog: 7 RigidBench clips measured. $^\ast$: above the real videos, exact binomial test.}
\label{tab:f2-A}
\end{table}

\secbreak
\subsection{Entanglement}
\label{app:x-f3}\label{sec:f3}\label{app:f3}

Cam uses first frames whose real camera is static: 205 of 414 in MoProbe-H (204 handheld, 5 undecided) and 109 of 110 in MoProbe-P. Direction, timing and edge analyses use all MoProbe-H frames.

\begin{figure}[!htbp]
\centering
\includegraphics[width=\textwidth]{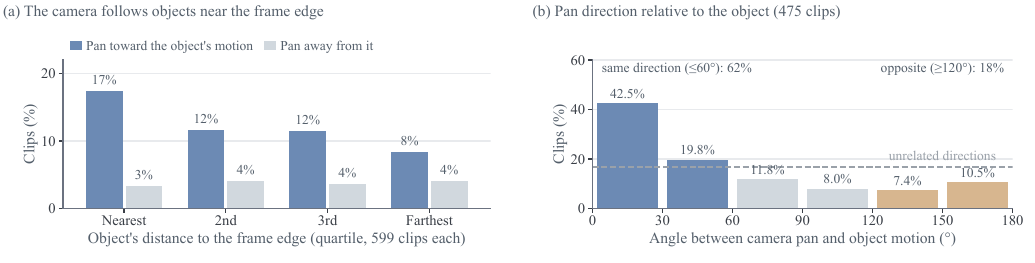}
\caption{\textbf{The camera follows the object.} (a) Pans by the object's distance to the frame edge (2,396 clips); (b) angle between pan and object motion (475 clips).}
\label{fig:f3quantb}\label{fig:f3edge}\label{fig:f3}
\end{figure}

\paragraph{Static cameras are generated as moving, and the camera follows the object.}
Figure~\ref{fig:f3strips}, Tables~\ref{tab:f3-A} and~\ref{tab:f3-robust}, and Figure~\ref{fig:f3quantb}.
\begin{table}[!htbp]
\centering
\small
\setlength{\tabcolsep}{4pt}
\begin{adjustbox}{max width=\textwidth}
\begin{tabular}{l c c c c c c c}
\toprule
& Real videos & \wanA & \wanT & \hy & \cog & \ltx & All five \\
\midrule
MoProbe-H (paired) & 0/205 & 186/353 (53\%) & 210/360 (58\%) & 113/360 (31\%) & 177/357 (50\%) & 86/357 (24\%) & 772/1,787 (43\%) \\
MoProbe-P & 0/109 & 26/109 (24\%) & 9/109 (8\%) & 10/109 (9\%) & 35/109 (32\%) & 59/109 (54\%) & 139/545 (26\%) \\
\bottomrule
\end{tabular}
\end{adjustbox}
\caption{\textbf{Camera motion on static-camera frames.} Moving / scorable clips.}
\label{tab:f3-A}

\vspace{6pt}
\begin{tabular}{l c c c c c}
\toprule
& & \multicolumn{2}{c}{Camera moving} & \multicolumn{2}{c}{Object displacement} \\
\cmidrule(lr){3-4}\cmidrule(lr){5-6}
Five models & Clips & without & with & without & with \\
\midrule
Empty prompt $\to$ the sentence only & 191 & 49\% & 35\%$^\ast$ & 95\,px & 57\,px$^\ast$ \\
True prompt $\to$ + the sentence & 196 & 33\% & 28\% & 84\,px & 92\,px \\
\bottomrule
\end{tabular}
\caption{\textbf{``The camera is fixed and does not move.''} on 40 static-camera MoProbe-H frames; per model in Figure~\ref{fig:f3quanta}. $^\ast$: paired bootstrap.}
\label{tab:f3-fixed}
\end{table}

\begin{table}[!htbp]
\centering
\small
\setlength{\tabcolsep}{4pt}
\begin{tabular}{l c c c c}
\toprule
Camera fit & Clips & Same direction (\%) & Opposite (\%) & Random pairing (\%) \\
\midrule
All background points & 475 & 62 & 18 & 33 \\
Background far from moving objects and hands & 688 & 61 & 16 & 34 \\
\midrule
Onset threshold & Clips & Camera lag (s): median (IQR) & Object first (\%) & Camera first (\%) \\
\midrule
8 px & 589 & 0.25 ($-0.06$--0.94) & 50 & 15 \\
4 px & 654 & 0.13 ($-0.08$--0.44) & 35 & 16 \\
16 px & 365 & 0.50 (0.00--1.33) & 62 & 14 \\
\midrule
Camera speed & Clips & Object moving (px/s) & Object still (px/s) & Faster when moving (\%) \\
\midrule
& 301 & 13.7 & 6.4 & 76 \\
\bottomrule
\end{tabular}
\caption{\textbf{Camera follows the object} (MoProbe-H, five models). Direction: camera translation $\ge16$\,px and a moving object; same $\le60^\circ$, opposite $\ge120^\circ$; far fit: points $>32$\,px from movers. Onset: leads $>0.25$\,s.}
\label{tab:f3-robust}
\end{table}

\begin{figure}[!htbp]
\centering
\includegraphics[width=\textwidth]{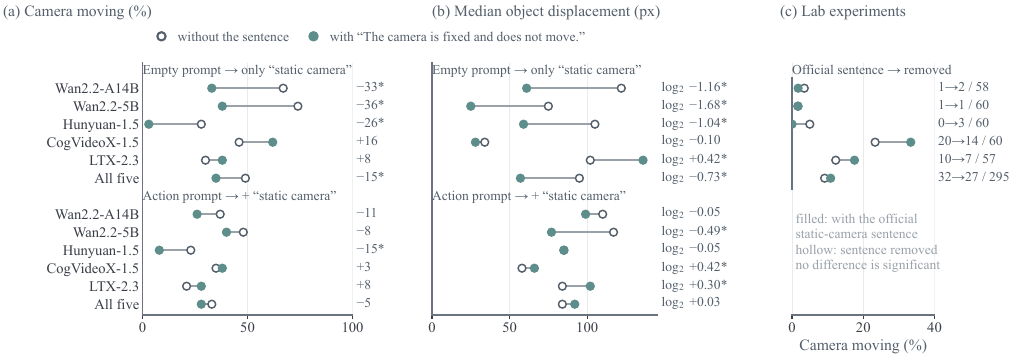}
\caption{\textbf{Camera prompts.} (a, b) Adding ``The camera is fixed and does not move.'' per model ($^\ast$: paired bootstrap); (c) Physics-IQ with and without its official sentence (no difference significant).}
\label{fig:f3quanta}
\end{figure}

\paragraph{A ``static camera'' prompt also stills the object; Physics-IQ's camera sentence changes little.}
Figures~\ref{fig:fixedcam} and~\ref{fig:f3quanta}. All our Physics-IQ values use the official descriptions, which end with ``Static shot with no camera movement.''

\paragraph{The pattern holds on eight other datasets, with or without hands.}
Table~\ref{tab:f3-scope}. Prompts describe only the action.

\begin{table*}[!htbp]
\centering
\small
\setlength{\tabcolsep}{3pt}
\begin{adjustbox}{max width=\textwidth}
\begin{tabular}{l l c c c c c c c}
\toprule
Dataset & Filming & Frames & Real video & \wanA & \wanT & \hy & \cog & \ltx \\
\midrule
Kinetics-700 val (hand--object) & YouTube, handheld & 149 & 0.56 & 0.60 & 0.55 & 0.31 & 0.30 & 0.34 \\
Charades test & consumer camera & 163 & 0.41 & 0.49 & 0.67 & 0.50 & 0.56 & 0.27 \\
MPII Cooking 2 & fixed ceiling camera & 177 & 0/177 & 0.05 & 0.12 & 0.32 & 0.28 & 0/177 \\
BEHAVE test & fixed Kinect & 89 & 0/89 & 0.82 & 0.97 & 0.40 & 0.05 & 0.10 \\
PISA real falls & phone mount & 118 & 0/118 & 0.35 & 0.14 & 0.01 & 0.58 & 0.60 \\
VBench-I2V photos & mixed photos & 60 & — & 0.73 & 0.74 & 0.59 & 0.46 & 0.77 \\
Physics-IQ & lab tripod & 60 & 0/59 & 0.02 & 0.02 & 0/60 & 0.33 & 0.18 \\
Morpheus & lab tripod & 60 & 0/59 & 0.12 & 0.10 & 0.41 & 0.20 & 0.34 \\
\bottomrule
\end{tabular}
\end{adjustbox}
\caption{\textbf{Camera motion across datasets.} Share of scorable clips with a moving camera (zeros as counts). On the first four sets all models but \ltx use a fixed random 60 frames.}
\label{tab:f3-scope}
\end{table*}

\paragraph{\ours on the three failures.}
Table~\ref{tab:mpsub-full}, under the same generation protocol as \wanA.

1

\begin{table}[!htbp]
\floatsection{Generation, Measurement, Reliability and Statistics}{app:fset}\label{app:annot}
\centering
\small
\setlength{\tabcolsep}{3.5pt}
\begin{adjustbox}{max width=\textwidth}
\begin{tabular}{l l l c l l l c l}
\toprule
Model & Code & Output & Steps & Guidance & Scheduler & Neg.\ prompt & Seed & Not the official default \\
\midrule
\wanA & diffusers & $832{\times}480$, 81 @ 16\,fps & 40 & CFG 5.0 & UniPC, shift 3.0 & Wan & per item & CFG 5.0, shift 3.0 (3.5, 5.0) \\
\wanT~\cite{wan2025} & diffusers & $1280{\times}704$, 121 @ 24\,fps & 50 & CFG 5.0 & UniPC, shift 5.0 & Wan & 42 / 43 & — \\
\hy~\cite{hunyuanvideo15} & diffusers & $816{\times}480$, 97 @ 24\,fps & 30 & CFG 6.0 & Flow Euler, shift 5.0 & none & 42 / 43 & 97 frames, 30 steps (121, 50) \\
\cog~\cite{yang2025cogvideox} & diffusers & $1360{\times}768$, 81 @ 16\,fps & 50 & CFG 6.0, dynamic & DDIM & none & 42 / 43 & dynamic CFG; no negative prompt \\
\ltx~\cite{ltx2} & official CLI & $768{\times}448$, 121 @ 24\,fps & 30\,+\,3 & CFG 3.0, STG 1.0 & default & custom & 42 / 43 & distilled LoRA 0.6; own negative prompt \\
\bottomrule
\end{tabular}
\end{adjustbox}
\caption{\textbf{Generation settings of the five models}, unchanged except in the guidance sweep. First frames are fitted into $1280\times720$ with black padding and cropped back. \wanA switches experts at 0.9.}
\label{tab:gen}\label{app:gen}
\end{table}

\begin{table}[!htbp]
\centering
\small
\setlength{\tabcolsep}{4pt}
\begin{adjustbox}{max width=\textwidth}
\begin{tabular}{l l l}
\toprule
Step & Tool & Setting \\
\midrule
Working frames & — & $448\times256$, first 4\,s; 12\,fps (24-fps models, real SSv2) or 16\,fps \\
Instance masks & SAM~2.1~\cite{ravi2025sam2} Hiera-L & automatic, 32 points per side; $\le16$ instances, $\le20\%$ of the content, $\le35\%$ of the border \\
Point tracks & CoTracker3~\cite{karaev2024cotracker3} & $6\times10$ background grid; 16-px dense grid; 12 points per object \\
Camera & similarity transform~\cite{umeyama1991} & moving: translation $\ge8$\,px, $|\ln s|\ge0.10$ or rotation $\ge3^\circ$ within 4\,s \\
Object displacement & camera-compensated centroid & moving $\ge8$\,px, still $\le4$\,px, onset 4\,px \\
People and hands & Grounding DINO~\cite{liu2024groundingdino} & ``hand. arm. person.'', box threshold 0.3, text threshold 0.2 \\
\midrule
Person-free frame & Grounding DINO & no box (score $\ge0.35$, area $\ge0.5\%$) in the first 0.25\,s of the real video \\
Invented agent & Grounding DINO, ``hand.'' & box for $\ge0.25$\,s within 2\,px of a moving object before it stops \\
Invented object & SAM~2 regions, DINOv2~\cite{oquab2024dinov2} & new region unlike frame 0 (cosine $<0.55$), $\ge0.4\%$ of the frame, persistent \\
Manual check & by hand & every flag, first frame vs.\ moment of appearance \\
\bottomrule
\end{tabular}
\end{adjustbox}
\caption{\textbf{Motion and confabulation measurement}, one pipeline for generated and real clips. Frames with $<60\%$ inliers are unreliable; a clip confabulates if it has an invented agent or object.}
\label{tab:instrument}\label{app:instrument}\label{tab:f2-rules}
\end{table}

\begin{table}[!htbp]
\centering
\small
\setlength{\tabcolsep}{4pt}
\begin{tabular}{l r l}
\toprule
Check & $n$ & Result \\
\midrule
Camera rule vs.\ blind manual labels & 78 clips & 94\% agree (73/78) \\
Camera rule on static-camera real videos & 109 & 0 moving \\
Inertia rules on real continuations & 56 / 60 / 26 & event recovered: relation 54, object 58, role 23 \\
Inertia rules vs.\ blind manual labels & 394 clips & 75\% agree (294/394), $\kappa=0.57$ \\
Inertia measured by hand / by the rules & 194 pairs & Same 65\% / 66\%; $\Delta_{\text{both}}=-4.7^\ast$ / $-2.2$ \\
Confabulation scanner on real videos & 92 & 4 flags, all false positives \\
Confabulation agent / object flags & 122 / 172 & 119 correct / all checked by hand \\
Prompt records vs.\ generation manifest & 5,751 clips & all match \\
Generated frame 0 vs.\ input first frame & 7,207 clips & median correlation 0.998 (other frames: 0.046) \\
Regeneration with the same seeds & 30 clips & 26 pixel-identical, 29 labels unchanged \\
\bottomrule
\end{tabular}
\caption{\textbf{Reliability and reproducibility.} Manual labels hide model, prompt and automatic decision; labels a rule cannot make were drafted by Claude and Qwen3-VL-32B independently, then checked by hand. $^\ast$: first-frame bootstrap.}
\label{tab:reliability}

\vspace{4pt}
\raggedright\small\noindent\textbf{Statistics.}\label{app:stats} Two-sided bootstrap tests at the 5\% level; a resampled unit (first frame, clip, sample, video or prompt) keeps all its values, and paired tests resample differences unit by unit. Generated vs.\ real rates: exact binomial test.
\end{table}

\begin{table}[!htbp]
\floatsection{Implementation Details of \ours}{app:impl}
\centering
\small
\setlength{\tabcolsep}{4pt}
\begin{tabular}{l l c l}
\toprule
Group (Eq.~\eqref{eq:s1loss}) & Term & Weight & Form \\
\midrule
Who moves: $\mathcal L_{\text{obj}}$ & motion probability $\pi$ & 5.0 & BCE + Dice (0.5) on the prompted object's motion region \\
& prompted-object score $s_k$ & 5.0 & BCE per slot and time step \\
\midrule
How it moves: $\mathcal L_{\text{dir}}$ & pixel / object direction & 1.0 / 1.0 & $1-\cos(\hat D,D)$ on moving pixels / object means \\
How it moves: $\mathcal L_{\text{mag}}$ & pixel / object magnitude & 1.0 / 1.0 & Smooth-L1 (scale 16\,px) along the true direction \\
How it moves: $\mathcal L_{\text{traj}}$ & motion / weak-motion region & $1.0{\times}4$ / $1.0{\times}1$ & $\rho(\hat D-D)$ on $\Omega_{\text{mov}}$ / $\Omega_{\text{weak}}$ \\
& object position & 1.0 & $\ell_2$ error of the mean displacement per mask \\
& trajectory segment $\mathcal L_{\text{seg}}$ & 0.5 & velocity error between adjacent steps (/32\,px/s) \\
\midrule
What stays still: $\mathcal L_{\text{still}}$ & static objects & $1.0{\times}2$ & $\rho(\hat D-D)$ on $\Omega_{\text{still}}$ \\
& gated displacement $\mathcal L_{\text{gate}}$ & 0.25 & $\rho$ of the displacement outside the predicted mask \\
The camera stays still: $\mathcal L_{\text{bg}}$ & background & $1.0{\times}1$ & $\rho(\hat D-D)$ on $\Omega_{\text{bg}}$ \\
\bottomrule
\end{tabular}

\vspace{4pt}
\begin{tabular}{l l l}
\toprule
Region & Pixels ($160\times160$ grid) & Target \\
\midrule
$\Omega_{\text{mov}}$ & displacement $>1$\,px on mover objects & $D$ \\
$\Omega_{\text{weak}}$ & displacement 0.5--1\,px & $D$ (not set to zero) \\
$\Omega_{\text{still}}$ & static ($\le0.5$\,px) inside mover masks & $D$ \\
$\Omega_{\text{bg}}$ & static ($\le0.5$\,px) outside mover masks & $D$; real videos: stable 16-px cells only \\
Unknown & real videos: objects moving 1--3\% of the diagonal & ignored \\
\bottomrule
\end{tabular}
\caption{\textbf{Motion predictor losses and supervision regions.} $\rho(\mathbf r)=\sqrt{\|\mathbf r\|^2+\epsilon^2}$, $\epsilon=0.5$\,px, on displacements divided by 160; $\lambda_{\text{obj}}=5$, $\mathcal L_{\text{motion}}=\mathcal L_{\text{dir}}+\mathcal L_{\text{mag}}+\mathcal L_{\text{traj}}$. Movers: prompted actors, simulated objects, and real objects moving $\ge3\%$ of the diagonal ($\le1\%$: static); 1\% and 3\% of the $448\times256$ diagonal are 5.2 and 15.5\,px. Real-video $D$ comes from rigid fits to CoTracker3 tracks.}
\label{tab:s1loss}\label{tab:s1labels}
\end{table}

\begin{table}[!htbp]
\centering
\small
\setlength{\tabcolsep}{4pt}
\begin{adjustbox}{max width=\textwidth}
\begin{tabular}{l l l l}
\toprule
\multicolumn{2}{l}{\emph{Stage 1: motion predictor}} & \multicolumn{2}{l}{\emph{Stage 2: generator SFT}} \\
\midrule
Backbone & high-noise expert of \wanA, frozen & Trainable & LoRA (rank 32) + motion adapter, 212.3M per expert \\
Trainable & LoRA (rank 32, 153.4M), input / output layers, slot decoder & Adapter & hidden 128, depth 2, 3 scales, temporal attention \\
Inputs & first frame, umT5 text (64 tokens), instance masks & Noise levels & high $\sigma\in[0.9,0.999]$, low $[0.001,0.9]$ \\
Output & displacement field $7\times2\times160\times160$ & Clips & $448\times256$, 7\,fps, $\le41$ frames \\
Plan time steps & 5/24, 10/24, 15/24, 20/24, 1.2, 2, 4\,s & Data & 21,572 clips (PhyCo 14,015, Physics~101 6,237, SSv2 1,320) \\
Test-time masks & SAM~2.1 automatic, 16 largest, one per slot & Sampling weights & PhyCo 0.40, Physics~101 0.50, SSv2 0.10 \\
Motion gain & $2\,\mathrm{sigmoid}(\cdot)$ per object & Loss weight $w$ & 3 moving regions, 1.5 static objects, 1 elsewhere \\
Learning rate & $2\times10^{-5}$ (LoRA), $5\times10^{-5}$ (new layers) & Learning rate & $5\times10^{-5}$ (LoRA), $10^{-4}$ (adapter) \\
Steps, batch & 6,000 steps, batch 32 & Steps, batch & 4,000 of 8,000 (cosine), batch 16 \\
Compute & 8 H100, about 55 GPU hours & Compute & 8 H100 per expert \\
Data & 192,000 samples over 71,055 rows & \multicolumn{2}{l}{\emph{Stage 3: generator RL}} \\
\cmidrule(lr){3-4}
Sampling ratio & synthetic 57\%, simulation 21\%, real 22\% & Conditions & predicted plans of 1,024 clips (512 PhyCo, 512 Physics~101) \\
Physics~101 rows & main 1,423, Kinect 1,385, top-down 1,199 & Rollouts & $G=8$; UniPC, 30 steps, CFG 5, shift 3 \\
Real-video labels & moving $\ge3\%$ of the diagonal, static $\le1\%$ & Object score & $r_k=0.55\,r^{\text{pos}}_k+0.30\,r^{\text{seg}}_k+0.15\,r^{\text{on}}_k$ \\
Optimizer & AdamW, weight decay 0.01, 200 warmup steps & Step score & correct 1; $2\times$ off 0.75; $60^\circ$ off 0.5; still $-0.5$; opposite $-1$ \\
& & Penalties & $c_{\text{obj}}=0.6\,\ell_{\text{leak}}+0.5\,p_{\text{id}}$, $c_{\text{cam}}=0.2\,p_{\text{bg}}+0.2\,p_{\text{cam}}$; $R\in[-2,1]$ \\
& & Winner & best rollout if the group range is $\ge0.2$ (446 of 1,024 groups) \\
& & Training & 300 steps, winner with probability 0.5, LR $2\times10^{-5}$ / $5\times10^{-5}$ \\
& & Inference & UniPC, 30 steps, CFG 5, shift 3 \\
\bottomrule
\end{tabular}
\end{adjustbox}
\caption{\textbf{Training settings.} Diagonal percentages refer to the $448\times256$ working frame.}
\label{tab:hparams}\label{tab:hparams2}
\end{table}

\begin{figure}[!htbp]
\centering
\includegraphics[width=\textwidth]{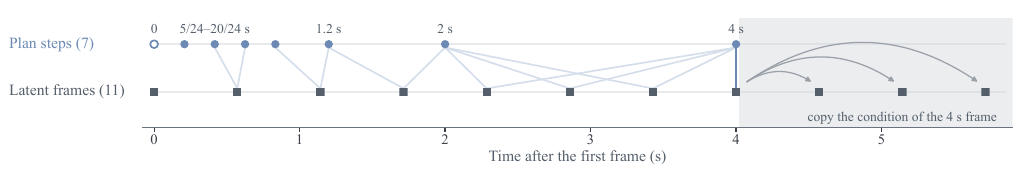}
\caption{\textbf{Plan time steps and latent frames.} Transforms are interpolated rigidly; frames after 4\,s copy the last planned condition.}
\label{fig:plantime}
\end{figure}

\begin{figure}[!htbp]
\centering
\begin{minipage}[c]{0.46\textwidth}
\centering
\includegraphics[width=\linewidth]{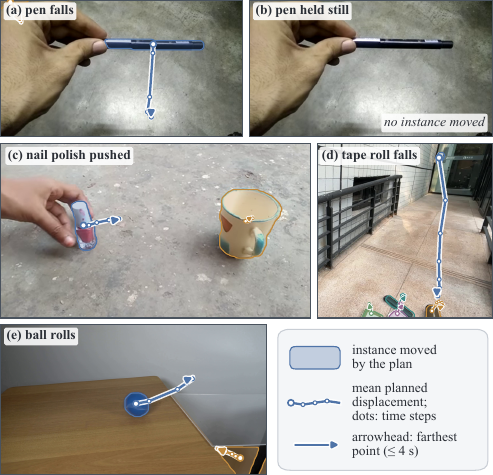}
\captionof{figure}{\textbf{Predicted plans.} Tinted: objects moving $\ge2\%$ of the width within 4\,s; lines end at the farthest point (arrow).}
\label{fig:plans}
\end{minipage}\hfill
\begin{minipage}[c]{0.51\textwidth}
\centering
\small
\setlength{\tabcolsep}{3pt}
\begin{tabular}{c l}
\toprule
Channel & Meaning \\
\midrule
0--15 & First-frame latents forward-warped to target positions \\
16--17 & Displacement at the target position ($\div$ width, height) \\
18 / 19 & Target-position mask / visibility \\
20 / 21 & Plan known at this step / plan provided \\
22 & Prompted-object score (at the target position) \\
23--24 & Displacement at the source position ($\div$ width, height) \\
25 / 26 & Motion probability / union of first-frame masks \\
\bottomrule
\end{tabular}
\captionof{table}{\textbf{Motion condition channels} per latent frame (timing in Figure~\ref{fig:plantime}).}
\label{tab:cond}

\vspace{6pt}
\begin{adjustbox}{max width=\linewidth}
\begin{tabular}{l c c c c}
\toprule
Held-out set & Scenes & Dir.\ acc.$\uparrow$ & \multicolumn{2}{c}{Endpoint err.$\downarrow$} \\
& & & Ours & Zero \\
\midrule
PhyCo simulation & 140 & 0.809 & \textbf{8.74} & 22.28 \\
Counterfactual synthetic & 64 & 0.814 & \textbf{4.30} & 8.11 \\
\quad release / hold pairs & 64 pairs & 0.993 & — & — \\
\bottomrule
\end{tabular}
\end{adjustbox}
\captionof{table}{\textbf{Motion predictor validation} (no video). Direction within $30^\circ$ of the true motion region (pairs: where targets differ); endpoint error in pixels on the $160^2$ grid.}
\label{tab:s1val}
\end{minipage}
\end{figure}

\begin{table}[!htbp]
\centering
\small
\setlength{\tabcolsep}{4pt}
\begin{tabular}{l c c l}
\toprule
Data source & Rows / scenes & Ratio & Content and labels \\
\midrule
Counterfactual synthetic & 28,143 / 3,000 & 0.45 & ImageNet~\cite{russakovsky2015imagenet} backgrounds and object cutouts, analytic motion, several prompts \\
Counterfactual, static & 6,564 / 3,000 & 0.12 & the same scenes, ``stay still'', zero-motion target \\
PhyCo simulation & 28,491 / 28,491 & 0.14 & 7 Kubric scene types; optical-flow labels \\
Billiards & 3,000 / 3,000 & 0.07 & Kubric; the prompt names the struck ball \\
Physics~101, main camera & 1,423 / 1,423 & 0.08 & ramp, fall, multi-object, liquid; measured labels \\
Physics~101, other cameras & 2,584 / 1,729 & 0.08 & the same; measured labels \\
SSv2 training set & 850 / 850 & 0.06 & static camera; measured labels \\
\bottomrule
\end{tabular}
\caption{\textbf{Motion predictor training data}, sampled at fixed ratios without replacement; 69,453 unique samples, 35,589 scenes.}
\label{tab:s1data}
\end{table}

\begin{table}[!htbp]
\floatsection{Evaluation Protocols and Reference Results}{app:protocol}
\centering
\small
\setlength{\tabcolsep}{4pt}
\begin{tabular}{l l c c}
\toprule
Benchmark & Check & Ours & Reference \\
\midrule
\multicolumn{4}{l}{\emph{Our scoring code vs.\ published results}} \\
Physics-IQ & Kandinsky-WM submission, Verified scorer, one run & 0.3030881912 & 0.3030881930 \\
& \quad mean $\pm$ s.d.\ of its 4 runs & 30.83 $\pm$ 0.86 & 30.8 $\pm$ 0.9 \\
VBench-I2V & official \wanA leaderboard videos (5,590): total & 88.11 & 88.16 \\
& \quad I2V score & 95.82 & 95.82 \\
& \quad quality score & 80.40 & 80.50 \\
Morpheus & real videos, mean of 9 categories (Fig.~8 of~\cite{zhang2025morpheus}) & 0.920 & 0.938 \\
\midrule
\multicolumn{4}{l}{\emph{Pretrained \wanA, official configuration}} \\
Physics-IQ & original scorer and descriptions, $1280\times720$, 81 frames, 1 run (\cite{wmreward2026}) & 37.12 & 38.3 \\
& \quad Verified scorer, bpp descriptions & 36.34 & — \\
PisaBench & $512\times512$, 361 clips (Table~4a of~\cite{selfrefining2026}): L2 & 0.140 & 0.132 \\
& \quad Chamfer distance / IoU & 0.375 / 0.070 & 0.348 / 0.069 \\
Morpheus & 720P, 16 experiments $\times$ 3 seeds: physical invariance & 0.639 & — \\
\midrule
\multicolumn{4}{l}{\emph{\ours (our protocol) vs.\ the official-configuration \wanA above}} \\
& & \ours & \wanA \\
PisaBench & L2$\downarrow$ / Chamfer distance$\downarrow$ (361 clips, paired) & \textbf{0.097}$^\ast$ / \textbf{0.239}$^\ast$ & 0.140 / 0.375 \\
& IoU$\uparrow$ & \textbf{0.089}$^\ast$ & 0.070 \\
Morpheus & physical invariance$\uparrow$ (48 videos, paired) & \textbf{0.781}$^\ast$ & 0.639 \\
\bottomrule
\end{tabular}

\vspace{4pt}
\begin{tabular}{l cccccccccc}
\toprule
RigidBench, \wanT & IoU & L2 & CD & ATE & ATE-3D & SI-MSE & SSIM & LPIPS & ID drift & BG drift \\
\midrule
Ours, the paper's recipe & 0.179 & 0.216 & 0.362 & 0.191 & 2.87 & 0.0293 & 0.922 & 0.057 & 0.510 & 0.793 \\
Table~3 of~\cite{rigidbench2026} & 0.183 & 0.220 & 0.370 & 0.200 & 2.64 & 0.0288 & 0.925 & 0.056 & 0.501 & 0.739 \\
\bottomrule
\end{tabular}

\caption{\textbf{Official-configuration checks}; BG drift in $10^{-3}$. $^\ast$: paired bootstrap (5,000; Morpheus also when clustered by experiment).}
\label{tab:repro}
\end{table}

\begin{table}[!htbp]
\centering
\small
\setlength{\tabcolsep}{4pt}
\begin{adjustbox}{max width=\textwidth}
\begin{tabular}{l l l l l}
\toprule
Benchmark & Items & Frames & Runs & Scoring code \\
\midrule
Physics-IQ & 198 views (66 scenarios $\times$ 3) & 41 @ 8\,fps (5\,s) & 4 (seeds 42--45) & Verified c2bca8a, original ec2c611 \\
PisaBench & 361 clips & 37 @ 7\,fps & 1 & 65866af (SAM~2.1-L) \\
RigidBench & 100 samples (5 tasks $\times$ 20) & 17 @ 7\,fps, first 2\,s scored & 1 & f0b8f29 \\
VBench-I2V & 1,118 prompts & 37 @ 7\,fps & 5 per prompt & fd18b3d \\
Morpheus & 16 experiments $\times$ 2 descriptions & 37 @ 7\,fps & 3 seeds (937, 1888, 5318) & ee3b6ae \\
\bottomrule
\end{tabular}
\end{adjustbox}
\caption{\textbf{Same-protocol evaluation} (last two rows of Table~\ref{tab:main}), all at $448\times256$ with official prompts (Physics-IQ: op and bpp descriptions; PisaBench: pillarboxed) and the default negative prompt of \wanA. Ablations (2)--(4) of Table~\ref{tab:abl} average three Physics-IQ runs.}
\label{tab:protocol}
\end{table}

\begin{table}[!htbp]
\centering
\small
\setlength{\tabcolsep}{4pt}
\begin{adjustbox}{max width=\textwidth}
\begin{tabular}{l l l l}
\toprule
Benchmark & Model & Value & Source \\
\midrule
Physics-IQ, V & \wanA & 32.2 & Verified leaderboard~\cite{radsch2026verified} (= Table~4), $1280\times720$, 4 runs \\
& \wanT & 27.7 & Verified leaderboard (added 2026-09-04) \\
& \hy & 33.4 & Verified leaderboard (= Table~4), $848\times480$ \\
& Veo 3.1 Fast & 29.96 & Verified leaderboard submission \\
& Grok Imagine Video / Sora 2 & 34.8 / 26.5 & Verified leaderboard (= Table~4), $1280\times720$ \\
\midrule
Physics-IQ, Orig. & \wanA\ / \hy & 35.4 / 29.7 & Table~3 of~\cite{radsch2026verified}, 4 runs \\
& Grok Imagine Video / Sora 2 & 32.9 / 12.7 & Table~3 of~\cite{radsch2026verified} \\
& \wanT & 22.1 & Table~2 of Phantom~\cite{phantom2026} \\
& PhysAlign / Phantom & 38.1 / 29.6 & \cite{physalign2026} / \cite{phantom2026} \\
& PhyCo & 36.3 & Table~2 of~\cite{phyco2026} (full method, Cosmos-Predict2-2B) \\
\midrule
PisaBench & \wanA & IoU 0.069 & Table~4a of~\cite{selfrefining2026}, $512\times512$ (ours: 0.070) \\
RigidBench & \wanT & L2 0.220 & Table~3 of~\cite{rigidbench2026} (ours: 0.216) \\
VBench-I2V & \wanA & 88.16 / 98.32 / 96.72 & leaderboard~\cite{huang2024vbenchpp}, without prompt optimization \\
& \wanT & 88.80 / 98.65 / 96.81 & leaderboard, Qwen prompt-optimized (no other row) \\
\bottomrule
\end{tabular}
\end{adjustbox}
\caption{\textbf{Cited values} ($^\dagger$ in Table~\ref{tab:main}); leaderboards read in October 2026.}
\label{tab:main-sources}
\end{table}

\begin{table}[!htbp]
\centering
\small
\setlength{\tabcolsep}{3.5pt}
\begin{adjustbox}{max width=\textwidth}
\begin{tabular}{l c c c c l l l l l}
\toprule
Model & Params & Steps & Guidance & fps & Physics-IQ & PisaBench & RigidBench & Morpheus & VBench-I2V \\
\midrule
\wanA & A14B & 50 / 40 & 5.0 / 3.5 & 16 & — & — & $1280{\times}704$, 33 & $1280{\times}720$ area, 81 & — \\
\wanT & 5B & 50 & 5.0 & 24 & — & $928^2$, 121 & — & $1056{\times}832$, 121 & — \\
\hy & 8.3B & 50 & 6.0 & 24 & — & $640^2$, 121 & $848{\times}480$, 49 & $704{\times}576$, 121 & — \\
\cog & 5B & 50 & 6.0, dynamic & 16 & $1360{\times}768$, 81 & $768^2$, 81 & $1360{\times}768$, 33 & $960{\times}768$, 81 & $1360{\times}768$, 81 \\
\ltx & 22B & 8\,+\,4 & — & 24 & $1664{\times}896$, 121 & $1216^2$, 121 & $1664{\times}896$, 49 & $1408{\times}1088$, 121 & $1664{\times}896$, 121 \\
MiniMax-H3 & 33B & 50 & — & 24 & $1344{\times}768$, 124 & $768^2$, 124 & $1376{\times}768$, 124 & $960{\times}768$, 124 & $1344{\times}768$, 124 \\
PhiZero & 4B+5B & 50 & — & 8 & $896{\times}512$, 33 & $896{\times}512$, 33 & $896{\times}512$, 33 & $896{\times}512$, 33 & $896{\times}512$, 33 \\
Motion-I2V & 3B & 25 & 7.0 & 3.75 & $512{\times}320$, 16 & $512{\times}320$, 16 & $512{\times}320$, 16 & — & $512{\times}320$, 16 \\
\bottomrule
\end{tabular}
\end{adjustbox}
\caption{\textbf{Our measurements and model sizes in Table~\ref{tab:main}}: output size and frames per benchmark (\wanA: RigidBench / Morpheus). Sizes exclude text and image encoders and VAEs: \wanA has two experts of 14.29B, one active per step; \ltx and MiniMax-H3 include the audio streams; PhiZero adds a 4.5B reasoner to \wanT; \ours adds 584M to \wanA, PhyCo 1.3B to Cosmos-Predict2-2B. Public weights and code, official prompts and scoring. Seeds: 42 (PhiZero 1); RigidBench: sample index, first 2\,s scored; Morpheus: 937, 1888, 5318, better description; VBench-I2V: five videos per prompt. PhiZero reports 41.2 on Physics-IQ with rewritten descriptions; with them our run gives 40.86.}
\label{tab:main-settings}\label{tab:main-settings2}\label{tab:params}\label{app:params}
\end{table}

\end{document}